\documentclass[11pt,a4paper]{article}

\usepackage[margin=2.4cm]{geometry}
\usepackage{amsmath,amssymb}
\usepackage{iftex}
\ifPDFTeX
  \usepackage[T1]{fontenc}
  \usepackage{lmodern}
\fi
\usepackage{placeins}
\usepackage{booktabs}
\usepackage{array}
\usepackage{xcolor}
\usepackage{microtype}
\usepackage{enumitem}
\usepackage{tikz}
\usetikzlibrary{arrows.meta,positioning}
\usepackage{pgfplots,pgfplotstable}
\usepgfplotslibrary{groupplots}
\pgfplotsset{compat=1.18}
\usepackage[hidelinks]{hyperref}
\usepackage{url}

\DeclareUrlCommand\lean{\urlstyle{tt}}
\makeatletter
\g@addto@macro\UrlBreaks{\do\.\do\_}
\makeatother

\setlist{itemsep=2pt,topsep=4pt}
\newcolumntype{L}[1]{>{\raggedright\arraybackslash}p{#1}}
\hypersetup{
  pdftitle={Theorem Reuse and the Language of a Formalization},
  pdfauthor={Michael Alexander and Philipp Petersen},
  pdfsubject={Predicting transfers from Lean 4 projects to Mathlib with LeanMine},
  pdfkeywords={formal mathematics, Lean 4, Mathlib, theorem reuse, proof mining, LeanMine}
}
\title{Theorem Reuse and the Language of a Formalization}

\author{Michael Alexander\thanks{University of Vienna, Austria.} \and
  Philipp Petersen\thanks{Faculty of Mathematics, University of Vienna, Austria.}}
\date{December 19, 2026}

\begin{document}
\maketitle

\begin{abstract}
Can the way a theorem is stated and proved reveal its general value beyond the problem that motivated it?
For a theorem in a Lean project, one sign of that wider value is its later inclusion in Mathlib, Lean's shared mathematics library.
We ask whether that later decision could have been anticipated from an earlier version of the project.
To study this question, we use LeanMine to trace the project declarations mentioned in each theorem's statement and proof and to search for related results in Mathlib.
LeanMine uses these relationships to rank candidates for transfer. It gives lower priority to theorems whose statements it can derive by applying an existing Mathlib result in the project.
Our comparison rule also uses this proof search and gives priority to theorems in files that import no other file from their project.
Across the full lists, LeanMine did better in 17 of 19 projects at placing theorems that later entered Mathlib ahead of those with no recorded transfer.
With a budget of up to 100 suggestions per project, LeanMine's lists contained more later transfers in each of the three test groups, but the size of that advantage remains uncertain. In each group the 95\% interval for the number of additional transfers included zero.
The main failure mode we identified was judging lemmas individually when they moved as a family.
In the polynomial Freiman–Ruzsa project, the original ranking penalized lemmas because they used a definition introduced by the project.
Mathlib later adopted that very definition together with 59 of those lemmas.
\end{abstract}

\FloatBarrier
\section{Introduction}\label{sec:intro}

\noindent\emph{Can the mathematical importance of a theorem be inferred from the structure of its formalization?}
One reason to attach importance to a lemma is that it proves useful beyond the argument that gave rise to it.
In the proof assistant Lean~4~\cite{lean4}, one sign of that wider interest is the move of a theorem from a project into Mathlib, the shared mathematics library~\cite{mathlib}.
We call this a \emph{transfer}.
We ask whether we can anticipate a transfer from an earlier version of the project.

One way to anticipate a transfer is to ask whether a lemma can already be stated using Mathlib's definitions. The next two examples show why it also matters how a project uses the lemma and the definitions in its statement.

\paragraph{Relationships within a project.}

In the formalization of Carleson's theorem on the convergence of Fourier series~\cite{becker2024blueprint,becker2026formalizing}, both estimates below can be stated using Mathlib alone. Their connection becomes apparent only in the proof of the sum bound, which uses the project's integral bound.
In both estimates $k$ is a nonnegative integer and $c>0$ is real, and $M\geq 0$ in the integral and $M\in \mathbb N \cup \{0\}$ in the sum.
\begin{subequations}
\begin{align}
  \text{Integral bound}\qquad &
    \int_0^M x^k e^{-cx}\,dx \leq \frac{k!}{c^{k+1}},
    \label{eq:carleson-integral}\\[2pt]
  \text{Sum bound}\qquad &
    \sum_{0\leq j<M} j^k e^{-cj} \leq \frac{e^c\,k!}{c^{k+1}}.
    \label{eq:carleson-sum}
\end{align}
\end{subequations}
The project proves~\eqref{eq:carleson-integral} using the gamma function.
To prove~\eqref{eq:carleson-sum}, it bounds the sum by $e^c$ times the integral and then applies its integral lemma~\eqref{eq:carleson-integral}. Mathlib later accepted both lemmas in the same pull request (Appendix~\ref{sec:case}).

In the formalization of the polynomial Freiman--Ruzsa project (PFR)~\cite{pfr}, another issue arose.
In Mathlib, a measure $\mu$ takes values in $[0,\infty]$.
The contributors to the PFR project introduced a separate definition for its real-valued counterpart, $\mu_{\mathbb R}(A)=\rho(\mu(A))$, where, by Mathlib's conversion, $\rho\colon[0,\infty]\to\mathbb R$ sends each finite value to its real value and $\infty$ to zero.
Interestingly, the PFR formalization states the lemma: "For a finite measure, the mass of a finite set of measurable points is the sum of their individual masses" twice.
One formulation uses the project's definition $\mu_{\mathbb R}$ and the other $\rho(\mu(A))$.
A rule favoring expressibility in Mathlib's vocabulary would prefer the second option.
Yet Mathlib adopted the definition of $\mu_{\mathbb R}$ and 59 similar lemmas using this definition in a single pull request (Section~\ref{sec:pfr}).

\paragraph{Using LeanMine to predict transfers.}
To test how much these relationships reveal about later library choices, we use LeanMine to rank the theorems present in an earlier version of a project.
We then check how high it ranked the theorems that later entered Mathlib.
Section~\ref{sec:leanmine} follows one run of LeanMine from the compiled project to the ranked list.\footnote{The tool and its pipeline are available at \url{https://github.com/leanmine-project/leanmine}.}

For each theorem, LeanMine counts the distinct definitions and lemmas from the project that appear directly in its statement, and separately counts those in its proof.
The first rule we tested (v1) favors lower counts and also takes proof size into account.
LeanMine retrieves related results from the version of Mathlib available at the time and tries to prove the candidate from them.
If Lean verifies a proof using Mathlib alone, the candidate receives lower priority.
Later versions treat definitions in files with no project imports as easier to move and can prioritize folders set aside for Mathlib.
Section~\ref{sec:method} explains why these choices change a theorem's rank.

\begin{figure}[htb]
	\centering
	\begin{tikzpicture}
		\definecolor{lmRank}{HTML}{006F71}
		\definecolor{lmHits}{HTML}{A84B25}
		
		\pgfplotstableread{
			row   auc   aucLo  aucHi   hits   hitsLo  hitsHi
			3    6.1    0.5    12.9    11      -18     37
			2   11.4    6.4    17.8    12       -8     32
			1   17.2    7.4    24.9    29        0     48
		}\lmData
		
		\newcommand{\lmGroup}[3]{%
			\shortstack[l]{\textbf{#1}\\[-.2ex]{\scriptsize #2 projects, #3 transfers}}}
		\newcommand{\lmZeroLine}{%
			\addplot[black!55, line width=.55pt, no marks, forget plot]
			coordinates {(0,.55) (0,3.55)};}
		
		\pgfplotsset{
			leanmine axis/.style={
				scale only axis, height=3.05cm,
				ymin=.55, ymax=3.55, enlargelimits=false,
				axis lines*=left, axis line style={draw=none},
				major tick length=0pt, tick style={draw=none},
				xmajorgrids, major grid style={black!18, densely dotted},
				tick label style={font=\sffamily\scriptsize},
				xticklabel style={inner sep=1.5pt},
				xlabel style={font=\sffamily\footnotesize},
				title style={font=\sffamily\small\bfseries},
			},
			leanmine groups/.style={
				ytick={1,2,3},
				yticklabels={{\lmGroup{Control 2}{4}{209}},
					{\lmGroup{Control 1}{6}{368}},
					{\lmGroup{Held-out set 1}{9}{634}}},
				yticklabel style={font=\sffamily\footnotesize, anchor=east, inner sep=0pt, xshift=-3pt},
			},
			leanmine interval/.style={
				only marks, mark size=2.7pt, point meta=x,
				nodes near coords={\pgfmathprintnumber[fixed,showpos]{\pgfplotspointmeta}},
				every node near coord/.append style={font=\sffamily\scriptsize\bfseries,
					anchor=south, yshift=2.5pt, inner sep=.6pt},
				error bars/x dir=both, error bars/x explicit,
				error bars/error bar style={line width=1.1pt},
				error bars/error mark options={rotate=90, mark size=2.1pt, line width=.8pt},
			},
		}
		
		\ifdim\linewidth<11.5cm
		\edef\lmPlotWidth{\the\dimexpr.55\linewidth\relax}
		\def\lmColumns{1}\def\lmRows{2}
		\pgfplotsset{leanmine second/.style={leanmine groups}}
		\else
		\edef\lmPlotWidth{\the\dimexpr.31\linewidth\relax}
		\def\lmColumns{2}\def\lmRows{1}
		\pgfplotsset{leanmine second/.style={ytick=\empty}}
		\fi
		
		\begin{groupplot}[
			group style={group name=leanmineTransfers, columns=\lmColumns, rows=\lmRows,
				horizontal sep=.09\linewidth, vertical sep=1.7cm},
			leanmine axis, width=\lmPlotWidth,
			]
			\nextgroupplot[
			leanmine groups,
			xmin=-10, xmax=30, xtick={-10,0,10,20,30},
			xticklabels={$-10$,$0$,$+10$,$+20$,$+30$},
			title={\textcolor{lmRank}{Whole-project ranking}},
			xlabel={AUC gain (percentage points)},
			]
			\lmZeroLine
			\addplot[leanmine interval, color=lmRank, mark=*,
			mark options={fill=lmRank, draw=white, line width=.45pt}]
			table[x=auc, y=row,
			x error minus expr=\thisrow{auc}-\thisrow{aucLo},
			x error plus expr=\thisrow{aucHi}-\thisrow{auc}
			] {\lmData};
			\nextgroupplot[
			leanmine second,
			xmin=-25, xmax=55, xtick={-20,0,20,40},
			xticklabels={$-20$,$0$,$+20$,$+40$},
			title={\textcolor{lmHits}{First 100 suggestions}},
			xlabel={Extra transfers per group},
			]
			\lmZeroLine
			\addplot[leanmine interval, color=lmHits, mark=diamond*,
			mark options={fill=lmHits, draw=white, line width=.45pt}]
			table[x=hits, y=row,
			x error minus expr=\thisrow{hits}-\thisrow{hitsLo},
			x error plus expr=\thisrow{hitsHi}-\thisrow{hits}
			] {\lmData};
		\end{groupplot}
	\end{tikzpicture}%
	\caption[Which theorems make it into Mathlib?]{Which theorems make it into Mathlib? LeanMine's gain over the file-import rule in three held-out groups. The left panel shows the change in mean per-project AUC, the chance that a later transfer ranks above a theorem with no recorded transfer. The right panel counts additional transfers among the first 100 suggestions per project, summed within each group. Bars are paired 95\% bootstrap intervals from resampling modules within projects. Table~\ref{tab:rounds_results} gives the underlying results.}
	\label{fig:leanmine-transfers}
\end{figure}
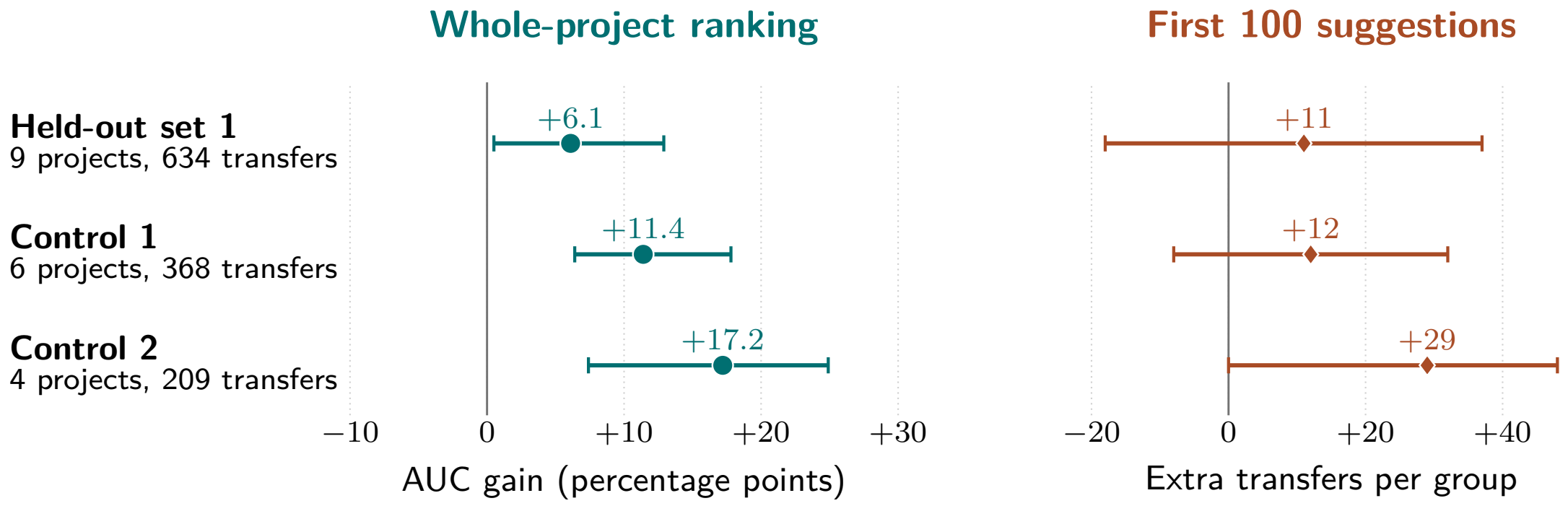

\paragraph{What our tests showed.}
The Carleson project and the PFR project informed the design of LeanMine.
We then tested successive versions on three groups totaling 19 further projects.
We fixed each rule before examining individual outcomes in its test group.
Our comparison rule looks first in files that import nothing from the rest of their own project.
Figure~\ref{fig:leanmine-transfers} shows why ordering the full list well and finding more transfers in its first 100 places are different tests.

\begin{itemize}[leftmargin=*,itemsep=4pt]
\interlinepenalty=10000\relax
\item \textbf{Two transfers from the Carleson project outside the designated folder.}
Among 2{,}199 eligible theorems, v1 ranked the integral lemma~\eqref{eq:carleson-integral} 18th and the sum lemma~\eqref{eq:carleson-sum} 22nd.
Both lay outside the project contributors' Mathlib folder.
The top 100 included 20 later transfers, compared with 22 for a rule using folders and comments.
When we removed just the preference for statements that mention fewer distinct definitions or lemmas from the Carleson project, the number of later transfers in v1's first 100 fell from 20 to 10 (Sections~\ref{sec:carleson-results} and~\ref{sec:ablations}).

\item \textbf{The main failure was judging PFR lemmas one at a time.}
The reference to $\mu_{\mathbb R}$ counted against each lemma separately, even though the definition and its lemmas moved as a family.
In its first 100 suggestions, v1 found 18 of PFR's 94 later transfers, 41 fewer than the file-import rule (Table~\ref{tab:pfr}).

\item \textbf{A better whole-project ranking in 17 of 19 projects.}
For each project, we measured the chance that a later transfer ranked above a theorem with no recorded transfer (AUC).
LeanMine's advantage over the file-import rule also held on average in each of the three test groups (Section~\ref{sec:roundresults}).

\item \textbf{An uncertain gain for a reviewer reading 100 suggestions.}
At 100 suggestions per project, LeanMine found 11, 12 and 29 more later transfers than the file-import rule, summed within the three groups, respectively.
The paired 95\% bootstrap intervals for these gains, computed by resampling files within projects, all include zero.
At this review budget the results are compatible with a tie.
Where contributors had designated a Mathlib folder, the comparison with prioritizing that folder was also inconclusive (Table~\ref{tab:rounds_results}).

\item \textbf{Shuffling dependencies barely changed one method's accuracy.}
In a separate experiment on 11 development projects, we kept the numbers of project and library references for each theorem but shuffled which declarations the references pointed to.
For a method that spreads scores along these links, AUC changed from $.639$ to $.638$ (Section~\ref{sec:negative}).
\end{itemize}

Overall, we demonstrate evidence that in many cases the likelihood of later inclusion in Mathlib is related to the structure of the formalization.
The gain over simple baselines is clearest across the full ranking.
However, there are failure modes in which our metrics are misleading or do not work well. 

\paragraph{Relation to human reviewers and language models.}
The decision to include a theorem in Mathlib remains with its reviewers and maintainers. 
LeanMine can inform that decision, but not make it. 
Language models may judge the general interest of a theorem better than a rule based on structure, but reading source text does not by itself compute exact dependencies or check proofs.
LeanMine, in turn, answers two concrete questions a reviewer must settle before a transfer, for every theorem of a project and by one specified procedure over its compiled dependency graph: whether one application of a Mathlib theorem proves the statement, and which project definitions and lemmas its statement and recorded proof use.
When LeanMine finds such a proof, it names the Mathlib theorem, and Lean's kernel has checked the proof.
When it finds none, the result means precisely that this fixed search failed.
In this study, LeanMine also serves as the measuring instrument: it measures how much of the later outcome the formal structure alone predicts.
Because its rules were frozen before each test, it can be evaluated on past transfers that a language model may have seen in training (Appendix~\ref{sec:mlmoves}).
Structure locates candidates and certifies facts about them, while judging their mathematical value remains with the maintainers, possibly assisted by a model that reads the shortlist.
We propose LeanMine as a first stage for reviewers and agents alike. 

\subsection*{Outline}
Section~\ref{sec:design} defines a transfer and the two measures of ranking quality.
After related work (Section~\ref{sec:related}), Section~\ref{sec:leanmine} describes the five stages of LeanMine.
Section~\ref{sec:method} explains what determines a theorem's rank, and Section~\ref{sec:rounds} tests the rankings on 19 further projects.
Section~\ref{sec:carleson} returns to the case studies of the Carleson project and PFR, and Section~\ref{sec:locality} tests which dependencies help predict transfers.
Sections~\ref{sec:discussion} and~\ref{sec:future} discuss what these results say about mathematical reuse and how to test the predictions on future transfers.

\FloatBarrier
\section{Dependence on a library and the transfer of theorems}\label{sec:design}

\subsection{Statements, proofs and the ambient library}\label{sec:ambient}

Let $\mathcal L$ be the version of Mathlib used by a project $P$, including the dependencies of Mathlib.
Let $D_P$ be the set of named declarations introduced by $P$.
Examples include a new type, a function defined on that type, and a lemma about the function.
For a Lean expression $e$, let $\operatorname{supp}_P(e)$ be the set of declarations in $D_P$ that $e$ refers to directly.

For each theorem $\sigma$, write $\varphi_\sigma$ for its statement and $p_\sigma$ for the proof recorded in the project.
We distinguish
\begin{equation}\label{eq:project-supports}
  S_\sigma=\operatorname{supp}_P(\varphi_\sigma),
  \qquad
  V_\sigma=\operatorname{supp}_P(p_\sigma).
\end{equation}
If $P$ has no dependencies outside $\mathcal L$, the condition $S_\sigma=\varnothing$ means that the statement is written entirely in the language of $\mathcal L$.
We call such a statement \emph{pure}.
In the presence of further libraries, membership of the constants in $\mathcal L$ must be checked separately.

The set $V_\sigma$ records which project declarations the given proof uses.
If that proof calls a project lemma, the same statement may still have a different proof using only $\mathcal L$.
For example, a theorem already in Mathlib might give the result in one step.
We search for a proof using only $\mathcal L$ and ask Lean to check any proof we find (Stage~3 in Section~\ref{sec:leanmine}).
There is a corresponding dependence on the choice of statement.
Unfolding a definition may change $S_\sigma$ even when the resulting proposition is definitionally equal to the original one.

The number of declarations citing $\sigma$ measures a third relation.
Whereas $S_\sigma$ and $V_\sigma$ describe what $\sigma$ uses, a citation count measures the use made of $\sigma$ within $P$.
The experiment on the Carleson project compares the predictive value of these two directions of dependence (Section~\ref{sec:carleson-results}).

\subsection{The historical criterion and the ranking problem}
Fix dates $t_0<t_1$ and let $\mathcal T_P$ be the eligible theorems of $P$ at $t_0$.
We set $Y_P(\sigma)=1$ if the histories of $P$ and Mathlib document a transfer by $t_1$, and $Y_P(\sigma)=0$ otherwise.
In particular, a theorem still awaiting review at $t_1$ has label zero.
Appendix~\ref{app:outcome} describes the treatment of changes of name, statement and file.
For the Carleson project, comments written by its contributors at $t_0$ also record which theorems they intended to move to Mathlib.

Let $s_P$ be a score computed at $t_0$, and order $\mathcal T_P$ by decreasing score, breaking ties deterministically.
To assess the whole ranking, consider two eligible theorems from the same project $P$.
Choose $\sigma^+$ uniformly at random from the theorems that had a documented transfer to Mathlib by $t_1$.
Independently choose $\sigma^-$ uniformly at random from those with no recorded transfer by that date.
The area under the receiver operating characteristic curve (AUC) measures how often the ranking gives the later transfer $\sigma^+$ a higher score than $\sigma^-$.
A tie counts as half a success.
\[
  A_P=\Pr\{s_P(\sigma^+)>s_P(\sigma^-)\}
      +\tfrac12\Pr\{s_P(\sigma^+)=s_P(\sigma^-)\}.
\]
If a method gives only an ordered list, we can compute AUC by counting how often the later transfer $\sigma^+$ appears earlier on the list than $\sigma^-$.

If $\sigma_{(i)}$ is the theorem of rank $i$, the number of transfers found with a budget of $k$ reviews is $H_k(P)=\sum_{i=1}^{\min(k,|\mathcal T_P|)}Y_P(\sigma_{(i)})$.
We report the mean of $A_P$ and the sum of $H_{100}(P)$ over projects.
The former gives each project equal weight.
The latter measures the yield of a fixed review budget per project.

\paragraph{Sampling and uncertainty.}
The Carleson project and PFR informed the design of the revised ranking.
We assess generalization on three subsequent sets of projects.
For the main comparisons we resample modules within projects, keeping methods paired.
We call a difference \emph{resolved} when its 95\% bootstrap interval excludes zero.
An interval containing zero leaves the direction or size of the gain uncertain.
The resampling describes variation across modules in the projects studied.
It does not account for selecting different projects or for systematic errors in the labels.

\paragraph{Other notions of reuse.}
A separate study follows moves between files within Mathlib.
Its inputs are source statements and its outcome is a change of position in the import graph.
We also audit large generated corpora for coverage and portability.
Table~\ref{tab:scorecards} identifies the data and outcome for each comparison.
The snapshots and audit populations are given in Appendix~\ref{sec:corpora}.

\begin{table}[!htbp]
\centering\footnotesize
\begin{tabular}{@{}L{0.19\textwidth}L{0.12\textwidth}L{0.17\textwidth}L{0.27\textwidth}L{0.13\textwidth}@{}}
\toprule
corpus & labels & sample size & methods scored & results\\
\midrule
\multicolumn{5}{@{}l}{\emph{Project theorems that subsequently entered Mathlib}}\\
Carleson project, cutoff 9~Jul 2025 & adjudicated & 2{,}199 theorems (52) & v1, baselines, ablations & Tables~\ref{tab:carleson}, \ref{tab:strata}, \ref{tab:scoreboard}, \ref{tab:ablation}\\
PFR, cutoff 8~Nov 2024 & automatic & 680 theorems (94) & v1, v2, baselines & Table~\ref{tab:pfr}\\
11 development projects & automatic; Carleson project adjudicated & 11 projects (780) & v3 to v6, learned and graph methods, programmed networks & Tables~\ref{tab:rounds_results}, \ref{tab:negative}, \ref{tab:wsp}\\
held-out set~1, Control~1, Control~2 & automatic & 9, 6 and 4 projects (634, 368, 209) & v1 to v3; v6 and programmed networks post hoc & Tables~\ref{tab:rounds_results}, \ref{tab:wsp}\\
Control~3 & automatic & 2 projects (135) & programmed networks, v3, v6, baselines; descriptive & Table~\ref{tab:wsp}\\
prospective arm & from June 2027 & 17 projects & v3, v5, v6, programmed networks & registered\\
\multicolumn{5}{@{}l}{\emph{Mathlib lemmas that moved to a more basic file, excluding bulk moves}}\\
Mathlib master, Jul 2024 to Dec 2026 & automatic, from source & development 7{,}639 lemmas (1{,}317); test 2{,}450 (455) & source features, open-weight and frontier language-model judges, weight edit, weight programming & Table~\ref{tab:mlmoves}\\
\bottomrule
\end{tabular}
\caption{Evaluation populations. For the project benchmarks, the numbers in parentheses count theorems with a documented transfer to Mathlib during the observation period. In the final row, they count lemmas that moved to a more basic file within Mathlib. The two blocks use different sampling schemes. The 11 development projects are the Carleson project, PFR and the nine projects in held-out set~1 after that set was scored. Their total includes the 52 adjudicated transfers of the Carleson project (Appendix~\ref{app:outcome}); the other ten projects have automatic labels.}
\label{tab:scorecards}
\end{table}

\FloatBarrier
\section{Related work}\label{sec:related}

\paragraph{Evidence of mathematical interest and reuse.}
A mathematical result can be interesting because it is surprising or because it has applications~\cite{colton2000}.
In~\cite{gangloff2026}, a model used features of theorem statements, proofs and their dependencies to predict which theorems already in Mathlib would later appear on curated lists.
A separate proposal measures a lemma's usefulness by how much proof code it saves elsewhere in the library~\cite{patel2026}.
In Mathlib, theorems with long proofs that delegated little work to named lemmas were cited less often in other proofs~\cite{he2026reuse}.
Our focus in this work is not on recognition and reuse within a library, but on the likelihood of transfer to another library.

\paragraph{Mining and selecting lemmas.}
Tools for the proof assistants Coq and Mizar can list the definitions and earlier results used in a theorem's statement or proof~\cite{alama2012}.
When Mathlib declarations were ranked by how many other declarations referred to them, the rule that proves $x=x$ came second~\cite{li2026network}.
Tracing the steps in existing proofs can also identify intermediate results that help automated provers~\cite{kaliszyk2015}.
A lemma frequently used in one development may depend on local definitions, while a lemma used once may transfer easily to another library.
LeanMine's original ranking favors theorems whose statements and proofs use few definitions or results from the project itself.
In our experiment on the Carleson project, we compared this ranking with two based on which project declarations refer to one another (caller count and the $Q_1$ proxy).
Table~\ref{tab:carleson} shows how well each ranking predicted later transfers to Mathlib.

\paragraph{Searching for an existing result.}
To find a function in a library, one can specify the types of its inputs and output~\cite{rittri1991}.
To find a lemma, one can specify its assumptions and conclusion.
For example, a search for a proof of $C$ from $A$ and $B$ can find a lemma that lists $B$ before $A$~\cite{delahaye2000}.
Loogle searches Mathlib by constant and type pattern~\cite{loogle}, and LeanSearch~v2 retrieves premises for a goal~\cite{leansearch2026}.
In Lean, \texttt{exact?} and \texttt{apply?} search the environment for a lemma that closes or reduces a goal.
For each project theorem, LeanMine searches the version of Mathlib available at the cutoff.
One way it finds candidates is to look for library theorems that share symbols with the project statement.
As in MePo~\cite{meng2009}, a shared symbol carries more weight if it occurs in fewer Mathlib statements.
Lean then checks whether applying a candidate proves the project statement.
A more general Mathlib theorem can supply the proof if the project statement is one of its special cases.

\paragraph{Similarity, equivalence and novelty.}
A search method introduced in~\cite{lessmann2026} finds equivalent statements among more than 200{,}000 Mathlib theorems by accounting for binder permutations and rewriting.
ASSESS evaluates the similarity of theorem statements~\cite{assess2025}.
A separate study examines how Lean can help check whether a proposed result is new~\cite{porto2026}.
We use similarity to retrieve candidates, then check a proposed derivation in Lean.
MathlibLemma generates and proves candidate lemmas.
Mathlib accepted a small selection of them~\cite{liu2026mathliblemma}.
We use the released proofs to test how often a single theorem from the project's version of Mathlib suffices to prove a screened statement (Appendix~\ref{sec:mathliblemma}).

\FloatBarrier
\section{LeanMine}\label{sec:leanmine}

\begin{figure}[!htbp]
\centering
\begin{tikzpicture}[
  node distance=3.2mm,
  box/.style={draw,align=center,font=\small,inner xsep=3pt,inner ysep=3pt,minimum height=1.5cm},
  st/.style={box,rounded corners=2pt,fill=blue!5,minimum width=1.60cm},
  io/.style={box,fill=white},
  ar/.style={-{Stealth[length=1.7mm]},semithick}]
\node[io] (input) {\textbf{Input}\\\texttt{.olean} files\\(project, Mathlib)};
\node[st,right=of input] (s0) {Stage 0\\provenance,\\audit};
\node[st,right=of s0] (s1) {Stage 1\\gated\\retrieval};
\node[st,right=of s1] (s2) {Stage 2\\grouping};
\node[st,right=of s2] (s3) {Stage 3\\one-step\\coverage};
\node[st,right=of s3] (s4) {Stage 4\\ranking};
\node[io,right=of s4] (output) {\textbf{Output}\\Ranked list\\+ JSON report};
\foreach \a/\b in {input/s0,s0/s1,s1/s2,s2/s3,s3/s4,s4/output}
  \draw[ar] (\a.east) -- (\b.west);
\end{tikzpicture}
\caption{LeanMine ranks project theorems for possible transfer to Mathlib. Stage~2 groups similar statements for joint review only.}
\label{fig:pipeline}
\end{figure}
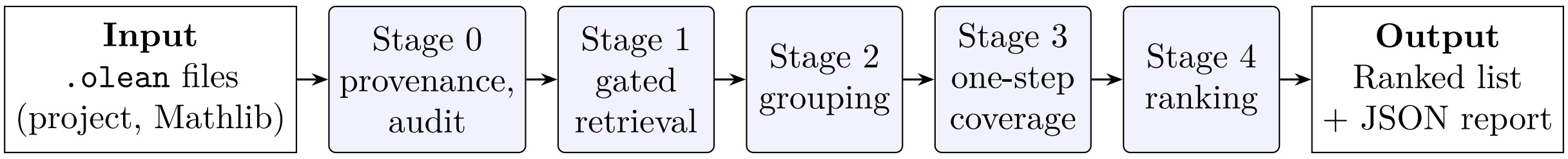

LeanMine starts with a compiled project and the exact version of Mathlib used to build it.
It reads statements, proofs, declaration names and module information from their \texttt{.olean} files.
Figure~\ref{fig:pipeline} shows how it uses these inputs to suggest which theorems to review for transfer.

\begin{description}[style=unboxed,leftmargin=0pt,itemsep=3pt]
\item[Stage 0.
Provenance and audit.] For each theorem, LeanMine counts the distinct project declarations used directly in its statement and makes a separate count for its recorded proof.
It also measures proof size and flags reliance on unfinished arguments or unexpected axioms.

\item[Stage 1.
Gated retrieval.] LeanMine looks for Mathlib lemmas whose conclusions have the same outermost symbol as the project theorem's conclusion, such as $=$ or $\leq$.
Among these lemmas it favors those that share rare symbols with the project statement.

\item[Stage 2.
Grouping.] LeanMine links theorems from different project files when their statements use very similar sets of symbols.
The resulting groups let a reviewer inspect related statements together.

\item[Stage 3.
One-step coverage.] LeanMine tries to prove the project statement by applying one of the lemmas found in Stage~1 or a Mathlib lemma cited in the recorded proof.
A successful application flags the theorem for lower priority. LeanMine reports separately whether the statement and the resulting proof use only Mathlib and its dependencies and whether the kernel accepts the proof on that basis.

\item[Stage 4.
Ranking.] LeanMine puts theorems flagged by the one-step coverage search last. It orders the other candidates using features such as the number of project declarations their statements and proofs mention.
It returns the ranked list and a JSON report.
\end{description}

The rankings use the compiled project without reading source comments or calling a language model at prediction time.
Appendix~\ref{app:implementation} gives the extraction and proof-checking procedures.

\FloatBarrier
\section{What determines a theorem's rank?}\label{sec:method}

A project definition can affect a theorem's priority in two different ways.
If it appears only in the proof, a different proof may avoid it.
If it appears in the statement, the definition must be available in Mathlib for the theorem to transfer as written.
This distinction motivates the original ranking in Section~\ref{sec:stage4}.
Section~\ref{sec:v3} explains how the ranking changes when a definition can move with its lemmas or when project contributors have set aside a folder for Mathlib.

\subsection{What the statement and the recorded proof use}\label{sec:immediate-dependencies}
For the two supports $S_\sigma$ and $V_\sigma$ defined in equation~\eqref{eq:project-supports}, LeanMine records $n_{\mathrm{sig}}(\sigma)=|S_\sigma|$ for the statement and $n_{\mathrm{val}}(\sigma)=|V_\sigma|$ for the proof.
The sum bound~\eqref{eq:carleson-sum} has $n_{\mathrm{sig}}=0$ because its statement uses only Mathlib concepts.
Its proof cites the project's integral bound~\eqref{eq:carleson-integral}.
That citation contributes one to $n_{\mathrm{val}}$, however many earlier results the integral bound's own proof uses.
In Section~\ref{sec:negative}, we test whether tracking which declarations a theorem cites and which earlier results they use helps us predict transfers to Mathlib more accurately.

\paragraph{When Mathlib already supplies a proof.}
The initial one-step search runs in the project environment. If an application succeeds there, the ranking demotes the candidate even if the proof uses a project declaration.
To certify coverage by Mathlib alone, LeanMine separately checks that the statement and proof refer only to Mathlib and its dependencies. The kernel of the corresponding Lean version then checks the proof. If the search finds no proof, a different proof may still exist.

\subsection{The original ranking rule}\label{sec:stage4}
The first ranking (v1) applies its criteria in order, using each one to break ties left by the previous criteria.
It puts theorems flagged by the one-step search last and, within each coverage class, demotes numerical bookkeeping statements (\emph{glue}).
It then prefers smaller $n_{\mathrm{sig}}$, smaller $n_{\mathrm{val}}$ capped at 50, and larger proofs, measured by the number of distinct subterms (\texttt{ProofNodes}, capped at 20{,}000).
The theorem name breaks remaining ties.
The implementation also tests purity immediately before $n_{\mathrm{sig}}$.
This redundant test leaves the ordering unchanged.
For example, once coverage and numerical bookkeeping are tied, a theorem with no project references in its statement ranks above one with a single such reference, even if the latter has a larger proof.
The priority of $n_{\mathrm{sig}}$ embodies an assumption that one can review a lemma independently of the definitions used to state it.
PFR provides a direct test of that assumption (Section~\ref{sec:pfr}).

\subsection{How definitions and folder choices change the ranking}\label{sec:v3}

Under v1, a project definition in the statement counts against a theorem even when the definition could move to Mathlib with it.
Version~2 discounts references to definitions in files that import no other project files.
After the first held-out test, we added a rule in v3 giving priority to theorems in folders that project contributors had set aside for Mathlib.
We fixed each revised ranking before its next evaluation (Section~\ref{sec:rounds}).

\paragraph{Portable definitions and a fitted score (v2).} v2 changes three things.
\begin{itemize}
\item \textbf{Portability.}
A module is \emph{standalone} if it imports no other module from the project.
Its declarations count as \emph{portable} because they might move to Mathlib together.
If $B$ is the set of these declarations, v2 counts only the remaining project references, $|S_\sigma\setminus B|$ in the statement and $|V_\sigma\setminus B|$ in the proof.
Whether the theorem already follows from Mathlib is a separate question.
\item \textbf{Coverage.}
Version~2 retains v1's coverage flags and adds three searches. An additional search lowers a theorem's rank only when its proof passes the Mathlib-only kernel check.
First, we try applying candidates from Lean's theorem index (its discrimination tree). For certain pairs of structurally related statements, we also retry the application while allowing Lean to unfold more definitions (its instance and default transparency settings).
Finally, we run the library search behind \texttt{exact?} on the 300 highest-ranked uncovered candidates stated in Mathlib's vocabulary.
\item \textbf{Score.}
Covered theorems and glue still go last.
The rest are sorted by a weighted sum of seven features.
We standardize each feature within the project.
  \begin{itemize}
  \item whether the theorem's module is standalone (weight 0.548),
  \item $-\log(1+n)$ for the number $n$ of non-portable project constants in the statement (2.467) and in the proof (1.061),
  \item whether Mathlib has a \emph{name sibling}, a theorem in the same namespace whose name differs in one \texttt{\_}-separated part of the last component, as the \lean{Ico} and \lean{Ioc} versions of a lemma do (0.414),
  \item the highest Stage~1 cosine similarity between the project statement and a Mathlib statement (0.717),
  \item the negative of the number of instance binders (arguments filled by typeclass search), with weight $-0.172$, and $-\log(1+\texttt{ProofNodes})$, with weight $-0.174$. Increasing either count raises the fitted score, with the other features held fixed.
  \end{itemize}
  The weights were fitted on the Carleson project and PFR by class-balanced logistic regression with an $L^2$ penalty, each project weighted equally.
  A signal entered the score only if it pointed the same way on both projects with a single-signal AUC of at least .55.
  Four candidates failed this test.
\end{itemize}

\paragraph{Priority for curated folders (v3).}
To recognize folders set aside for Mathlib, v3 checks whether the second component of the module name is \texttt{Mathlib}, \texttt{ForMathlib}, \texttt{ToMathlib}, \texttt{MathlibExtra} or \texttt{MathlibExtras}, ignoring capitalization.
It first separates covered theorems from the rest, as v2 does.
Within each group, theorems from standalone modules in a designated folder come first, followed by other theorems in designated folders and then by those outside them.
Within each tier, v3 uses v2's ranking and fitted weights.
If a project has no designated folder, the two versions give the same ranking.

\FloatBarrier
\section{Prediction across projects}\label{sec:rounds}

For each of 19 projects, we ranked the theorems in an earlier version and checked which were recorded as transfers to Mathlib during the following year.
We compared LeanMine with a rule that favors theorems in files that import no other files from the same project.
Where contributors had set aside a folder for Mathlib, we also tested a rule that favors theorems in that folder.
We measured how often each method ranked a later transfer above a theorem with no recorded transfer and how many transfers appeared in its first 100 suggestions per project.
We also checked how the results depended on the evidence used to identify transfers and the length of the observation period.

\subsection{Design and project selection}
We used the Carleson project and PFR to diagnose the initial ranking and fit the weights of v2.
In each subsequent round a protocol fixed the eligibility rules, outcomes, baselines and comparisons.
Before scoring a held-out set we recorded the source commit of the ranking.
Eligibility checks used aggregate transfer counts.
We inspected individual outcomes and rankings only after freezing the method for that round.
Each set served once as a held-out test of the designated version.
Subsequent use of its labels for development is identified below.
Appendix~\ref{sec:repro} describes the protocols.

Under the v2 protocol, a theorem was to count as covered only if Lean's kernel verified a proof using Mathlib alone.
Three of the four searches followed this rule.
In the first search, LeanMine recorded the result of the check but did not use it in the ranking.
Any proof found in the project environment lowered the theorem's priority, even if the proof relied on a project declaration.

\paragraph{Projects.}
Table~\ref{tab:rounds} lists the rounds.
\begin{itemize}
\item \textbf{Held-out set~1} (for v2).
On 10 December 2026, before computing any features, we initially selected five primary projects and three backups. We chose public projects with documented transfers, aiming for diversity in field, size and folder use.
We then added five further projects, after the transfer counts for FLT and Matroid were known but before any individual label or ranking was inspected.
We designated FLT, Matroid, Brownian motion, flt-regular and LeanCamCombi as the primary set.
SpherePacking, Toric, ClassFieldTheory and LeanCondensed also met the eligibility criteria.
The rules excluded sphere-eversion (its cutoff does not build) and LeanAPAP, infinity-cosmos and PNT+ (fewer than 15 transfers).
The primary comparison in this round was the number of transfers among the first 100 suggestions per project, summed over the five primary projects. Table~\ref{tab:rounds_results} also reports the results for all nine eligible projects.
\item \textbf{Control~1} (for v3), selected mechanically.
The candidates are the GitHub repositories named by URL in Mathlib commit messages between 1 December 2025 and 1 December 2026, without the projects used before.
The six included projects were \texttt{brauergroup}, \texttt{cslib}, \texttt{groebner\_proj}, \texttt{lml}, \texttt{physlean} and \texttt{sardmoreira}.
\item \textbf{Control~2} (for v4).
We applied the same rule to Mathlib commits from 1 December 2024 to 1 December 2025.
The four included projects were a formalization of Borel determinacy, \texttt{kolmogorov\_extension4}, \texttt{lean-orbifolds} and \texttt{ray}.
\item \textbf{Prospective arm.}
On 10 and 11 December 2026 the frozen versions ranked 17 of the projects above in their then-current state.
We committed the rankings with their SHA-256 digests.
We can label their outcomes from 10 June 2027.
\end{itemize}
For held-out set~1 and Control~1 the cutoff is the last commit before 1 December 2025 and the endpoint the last commit before 1 December 2026.
For Control~2 both dates are one year earlier.
A project is included if its cutoff builds in one attempt and the documentary labels of Appendix~\ref{app:labels} identify at least 15 transfers.
Before fixing the ranking for each round, we saw only the transfer count for each project.
We used the automatic labels for these projects without reviewing the matches individually.

\begin{table}[!htbp]
\centering\footnotesize
\begin{tabular}{@{}l L{0.34\textwidth} L{0.17\textwidth} L{0.25\textwidth}@{}}
\toprule
version & change & developed on & tested on\\
\midrule
v1 & lexicographic key (Section~\ref{sec:stage4}) & grh-lean, Corpus~B & Carleson project, PFR\\
v2 & portability, coverage, score (Section~\ref{sec:v3}) & Carleson project, PFR & held-out set~1 (9 projects)\\
v3 & folder tier before the score & the 11 projects above & Control~1 (6)\\
v4 & learned scores; none adopted, so v4 is v3 & the same 11 & Control~2 (4)\\
v5 & random forest in place of the score & the same 11 & prospective; controls post hoc\\
v6 & generated declarations last (Appendix~\ref{sec:v6}) & the same 11 & prospective; controls post hoc\\
WSP & networks with programmed weights in v3's frame (Appendix~\ref{sec:wsp}) & the same 11; 15 for selection & Control~3 (2, descriptive); prospective\\
\bottomrule
\end{tabular}
\caption{Development and evaluation sequence. The first three held-out tests used v2, v3 and v4, respectively. v4 retained v3's ranking. Comparisons of v5 and v6 on the two controls are post hoc. WSP denotes the separate experiments with programmed weights.}
\label{tab:rounds}
\end{table}

\paragraph{Comparators and measures.}
Imports2 gives priority to theorems whose modules import no other project module.
Directory2 first prioritizes modules in a designated Mathlib folder, placing standalone modules first within that folder.
Both use the same coverage check as v2.
The baseline tie-breakers are source proof length (longer first) and name, as in Section~\ref{sec:baselines}.
We report $H_{100}$ summed over projects and mean per-project AUC.
The intervals for paired differences use 1{,}000 bootstrap resamples of modules within each project (seed 42).

\subsection{Pairwise accuracy and the first hundred ranks}\label{sec:roundresults}

\begin{table}[!htbp]
\centering\footnotesize
\begin{tabular}{@{}l c c c c c c@{}}
\toprule
set (projects; transfers) & tested & v1 & tested version & baseline & difference @100 & difference AUC\\
\midrule
\multicolumn{7}{@{}l}{\emph{against Imports2}}\\
held-out set 1 (9; 634) & v2 & 148 / .604 & 180 / .657 & 169 / .596 & $[-18,+37]$ & $[+.005,+.129]$\\
\quad primary five (5; 376) & v2 & 64 / .606 & 86 / .667 & 83 / .580 & $[-13,+24]$ & $[+.014,+.173]$\\
Control~1 (6; 368) & v3 & 104 / .652 & 99 / .705 & 87 / .591 & $[-8,+32]$ & $[+.064,+.178]$\\
Control~2 (4; 209) & v3 & 67 / .687 & 63 / .659 & 34 / .487 & $[0,+48]$ & $[+.074,+.249]$\\
\multicolumn{7}{@{}l}{\emph{against Directory2, projects with an upstreaming folder}}\\
held-out set 1 (7) & v2 & & 120 / .642 & 138 / .675 & $[-46,+15]$ & $[-.122,+.096]$\\
Control~1 (2) & v3 & & 34 / .831 & 26 / .656 & $[-2,+23]$ & $[-.017,+.251]$\\
Control~2 (1) & v3 & & 22 / .480 & 23 / .458 & $[-13,+6]$ & $[-.104,+.131]$\\
\multicolumn{7}{@{}l}{\emph{development projects, in sample (11; 780)}}\\
 & v3 & & 287 / .717 & 251 / .638 & & \\
\bottomrule
\end{tabular}
\caption{Project-to-Mathlib transfers. In each pair of numbers, the first counts later transfers among the first 100 suggestions per project, summed over the group. The second is the mean AUC across those projects. The final two columns give 95\% intervals for the tested version minus the baseline on that row. Comparisons with v1 were exploratory. The development row uses Imports2 as the baseline. Directory2 scored 251 / .673.}
\label{tab:rounds_results}
\end{table}

\paragraph{Pairwise accuracy.}
Using the rounded means in Table~\ref{tab:rounds_results}, LeanMine improved mean AUC over Imports2 by .061, .114 and .172 in the three test groups, respectively (Figure~\ref{fig:leanmine-transfers}).
All three intervals lie above zero.
LeanMine had higher AUC in seven of the first nine projects and in all ten control projects.
Seven of the ten had no designated Mathlib folder, so the folder rule played no part in those seven improvements.

\paragraph{The first 100 candidates.}
Counting only the first 100 suggestions per project, LeanMine found 11, 12 and 29 more transfers than Imports2 in the three groups, respectively.
The 95\% intervals for these gains were $[-18,37]$, $[-8,32]$ and $[0,48]$.
All three include zero, so the gain at this review budget remains uncertain in each group.

\paragraph{Sensitivity to the coverage rule.}
In a post hoc analysis of held-out set~1, we applied the stricter rule to both v2 and Imports2 using the saved search results, without rerunning the searches.
Across the five primary projects, v2 still found 86 transfers among the first 100 suggestions per project, while Imports2 found 82 instead of 83.
Across all nine projects, the totals fell from 180 to 176 for v2 and from 169 to 168 for Imports2.
In both comparisons, the 95\% interval for the difference in counts between the two methods still included zero.
Over the nine projects, the mean AUC advantage of v2 over Imports2 fell from .061 to .059 (95\% interval $[+.003,+.129]$).

\paragraph{Recorded curation.}
Across the seven projects with a designated folder in the first set, the shortlists of 100 per project contained 138 transfers for Directory2 and 120 for v2.
Much of the difference came from FLT and Toric.
We introduced the folder rule in v3 after seeing this result.
Only three of the ten control projects have such a folder.
All intervals against Directory2 include zero, leaving considerable uncertainty about the additional value of ranking material that project contributors have already selected.

\paragraph{Comparisons with v1.}
On the primary five projects of the first set, v2 found 22 more transfers at rank 100 than v1 (interval $[0,44]$).
On the controls, v1 found 104 and 67, compared with 99 and 63 for v3.
Its mean AUC was lower on Control~1 (.652 versus .705) and higher on Control~2 (.687 versus .659).
These comparisons with v1 were exploratory.

\paragraph{Comparison with v2.}
On the six projects of Control~1, the planned comparison of v3 with v2 shows no clear difference: 99 against 98 transfers in the first 100 per project (95\% interval for the difference $[-3,+2]$) and mean AUC .705 against .701 ($[-.001,+.012]$).

\paragraph{The transfer of a theory of graphs.}
In Matroid, every method placed at most one of the 101 transfers in the first 100.
Of these transfers, 58 belonged to a theory of graphs that moved as a unit.
Its definitions depended on other project modules.
Even the project's designated folder contained 1{,}062 theorems.
Knowing that a theme or folder is promising leaves a substantial selection problem at the level of individual lemmas.

\subsection{Sensitivity to the transfer criterion}\label{sec:labelquality}

The automatic labels depend on evidence left by a transfer in Git.
For each development project we compared the full declaration names in its cutoff Mathlib with those in Mathlib on 1 December 2026.
We found 91 potential additional transfers, mostly generated declarations in FLT and Toric.
These would increase the count of 780 by about 12\%.
A further 48 name matches concern declarations still present in their projects, 45 of them in Matroid's theory of graphs.
Under the expanded labels, v3 found 319 matches at rank 100 and Imports2 found 261 (interval for the difference $[+3,+100]$).
We did not check the name matches statement by statement.

The observation window also affects the labels.
One year after the cutoff the automatic rule identified 28 transfers from the Carleson project.
Five months later it identified 42.
We used the automatic rule at both ends because only the later window was adjudicated.
The adjudication behind the 52 transfers used elsewhere confirmed 39 of the 42, rejected 3 and added 13 that the rule had not classified as transfers.
The first 100 gained similar numbers of transfers under all three rankings (v3 from 14 to 20, Imports2 from 12 to 20 and Directory2 from 13 to 20).
Extending the PFR window by 13 months added four transfers.
On these two projects we saw little evidence that the shorter window favored one ranking.

\FloatBarrier
\section{Two forms of transfer in the Carleson project and PFR}\label{sec:carleson}

In the Carleson project, only two of the 52 theorems that later entered Mathlib used a project declaration in their statements at the cutoff.
In PFR, 67 of 94 did.
We examine how the original rule, which favors statements with fewer such references, ranked the transfers in each project.
We use the reference implementation for the Carleson project and the Lean implementation for PFR.
Appendix~\ref{sec:impl} compares the two implementations.

\subsection{The formalization of Carleson's theorem}\label{sec:baselines}

\paragraph{Cutoff.}
We built all 96 modules of the Carleson project at commit \texttt{cf5e2782868a} (9 July 2025), using Lean v4.22.0-rc2 and Mathlib commit \texttt{fb81db9b3272}.
After excluding compiler helpers, private names, 18 theorems that rely on the placeholder \texttt{sorry} and one worked example, we had 2{,}199 eligible theorems, 906 of them in \texttt{ToMathlib/}.
LeanMine ranked them without using folder names, source comments or module imports.

\paragraph{Outcome labels.}
We followed the next 330 commits to the Carleson project through 4 December 2026 and the version of Mathlib used at each commit.
We looked for a result that disappeared from the project and appeared in Mathlib, allowing changes to names and statements.
An AI assistant reviewed ambiguous matches twice using the repository histories, without seeing the rankings.
For 50 of the 52 documented transfers, Lean verified that the later Mathlib result proves the original project statement.
Two convolution bounds moved in a revised form.
We counted these because the pull request explicitly records their transfer.
The 52 transfers came from 28 pull requests.
Four of the 52 cases were independent additions to Mathlib that replaced local copies in the project.
Appendix~\ref{app:labels} gives the adjudication procedure, the earlier automated labels (GT1 and GT2) and the disagreements between them.

\paragraph{Recorded intent.}
Fourteen statements follow comments indicating a plan to move them to Mathlib.
Ten of these lie outside \texttt{ToMathlib/}.
We take the first theorem after each such comment, or the first two when the comment requests both versions.
A ranking can recover this signal even when the intended transfer never happened.

\paragraph{Baselines.}
The four baselines based on folders, imports or comments demote the same two theorems as v1. They break ties by source proof length (longer first), then by name. Each of the four simpler controls below ranks by its own measure, with ties broken by name.
\begin{itemize}
\item \emph{Directory} gives priority to the selection made by project contributors.
Theorems in \texttt{ToMathlib/} whose module imports no project module come first, then the rest of \texttt{ToMathlib/}, then the others.
No maintainer actually ranked 2{,}199 theorems, so this is a constructed total order.
\item \emph{Imports} puts the 269 theorems whose module imports only Mathlib first.
It is independent of folder membership.
\item \emph{Comments} puts the 14 comment-flagged theorems first.
\item \emph{Directory+comments} promotes the comment-flagged theorems into Directory's top tier.
\item \emph{Proof length}, \emph{caller count}, the Kaliszyk--Urban $Q_1$ proxy~\cite{kaliszyk2015} and \texttt{ProofNodes} alone are simplified, folder-blind controls.
\end{itemize}
We added Imports and Comments after the initial analysis using cached features.

\subsection{Internal use, stated intent and subsequent transfer}\label{sec:carleson-results}

\begin{table}[!htbp]
\centering\footnotesize
\begin{tabular}{@{}llrrrrrrrrr@{}}
\toprule
 & & \multicolumn{6}{c}{documented transfers (52)} & \multicolumn{2}{c}{GT1 (76)} & flagged\\
\cmidrule(lr){3-8}\cmidrule(lr){9-10}\cmidrule(l){11-11}
ranking & uses & @50 & @100 & PRs & out & @200 & AUC & @100 & AUC & @100\\
\midrule
\textbf{LeanMine} & compiled terms & 9 & 20 & 14 & 5 & 33 & .922 & 21 & .837 & 8\\
Directory & folders & 11 & 23 & 15 & 0 & 32 & .783 & 20 & .720 & 2\\
Imports & module headers & 10 & 23 & 14 & 4 & 38 & .827 & 20 & .678 & 1\\
Comments & comments & 5 & 6 & 5 & 3 & 6 & .573 & 9 & .534 & (14)\\
Directory+comments & both & 10 & 22 & 14 & 3 & 35 & .822 & 21 & .774 & (11)\\
\midrule
Kaliszyk--Urban $Q_1$ & call graph & 2 & 3 & 3 & 0 & 11 & .539 & 2 & .531 & 2\\
caller count & call graph & 1 & 1 & 1 & 0 & 2 & .457 & 1 & .453 & 0\\
proof length & source & 0 & 1 & 1 & 0 & 1 & .528 & 1 & .483 & 0\\
\texttt{ProofNodes} alone & compiled terms & 0 & 0 & 0 & 0 & 2 & .425 & 0 & .382 & 0\\
\bottomrule
\end{tabular}
\caption{The Carleson project at the cutoff (2{,}199 theorems). The columns @$k$ count hits in the first $k$ under the outcome in the header. For the first 100, PRs counts distinct Mathlib pull requests and out counts transfers outside \texttt{ToMathlib/}. GT1 is the earlier automatic label. Parentheses mark methods that read the comments used to flag the 14 theorems. LeanMine denotes the v1 reference ranking. The independent Lean implementation finds 21 transfers from 16 pull requests at rank 100 with AUC .925 (Appendix~\ref{sec:impl}).}
\label{tab:carleson}
\end{table}

\paragraph{Use, size and transfer.}
Of the 52 later transfers, v1 placed 20 in its first 100.
Ranking theorems by how many project declarations cited them found one transfer in the first 100.
Ranking by the length of the proof in the source file also found one.
Ranking by the size of the compiled proof found none.
The corresponding whole-list AUCs were .922, .457, .528 and .425 (Table~\ref{tab:carleson}).
At 100 suggestions, v1 recovered a larger share of the 52 transfers than any of the four simplified controls, including the $Q_1$ proxy.
In this project, frequent use by other declarations was a poor guide to which lemmas would later enter Mathlib.
Portability alone also leaves open what maintainers will choose.
Our highest-ranked theorem, \lean{van_der_Corput}, compiled unchanged over Mathlib and remained in the Carleson project throughout the observation period.

\paragraph{Imports and folders.}
Directory and Imports each found 23 transfers in their first 100.
The interval for the recall difference between v1 and Imports was $[-43.8,+12.7]$ percentage points.
Over the whole ranking v1 scored .922 versus .827 for Imports and .783 for Directory.
Only the interval against Directory excluded zero, and this depended on two label corrections.
Appendix~\ref{sec:scoreboard} reports the intervals and sensitivity to the labels.

\paragraph{Comments by project contributors.}
Of the 14 theorems flagged in comments, v1 placed eight in the first 100 and twelve in the first 200.
Directory placed two in its first 100 and Imports one.
These annotations occurred in only seven modules.
The recall differences at 100 have intervals of $[0,+75]$ percentage points against both comparators.
For the full ranking, the corresponding AUC differences have intervals $[+.08,+.69]$ and $[+.09,+.56]$.
These comparisons use a different outcome from eventual transfer.
They ask whether the ranking recovers the intentions that project contributors recorded at the cutoff.

\subsection{Ranking theorems inside and outside the designated folder}\label{sec:strata}

Contributors to the Carleson project placed 906 of 2{,}199 theorems (41\%) in \texttt{ToMathlib/}.
These included 40 of the 52 documented transfers (77\%) and 57 of the 76 GT1 positives.
The overlap reflects both the contributors' intentions and the labeling rule.
A transfer requires the local copy to disappear, and contributors empty this folder as Mathlib accepts their pull requests.
The import baseline selects much of the same material.
Of 269 theorems in Mathlib-only modules, 253 lie inside the folder, including 88 of the first 100 under Imports.

How well does each method rank theorems once a reviewer has chosen where to look?
We split each ranked list into theorems inside \texttt{ToMathlib/} and theorems outside it, keeping their original order in each list (Table~\ref{tab:strata}).
We chose this comparison after inspecting the initial results.

\begin{table}[!htbp]
\centering\footnotesize
\begin{tabular}{@{}lrrrrr@{}}
\toprule
 & \multicolumn{3}{c}{documented transfers} & GT1 & flagged\\
\cmidrule(lr){2-4}
ranking & @50 & @100 & PRs @100 & @100 & @100\\
\midrule
\multicolumn{6}{@{}l}{\emph{Inside \texttt{ToMathlib/}}: 906 theorems; 40 transfers, 57 GT1, 4 flagged}\\
\textbf{LeanMine} & 9 & 20 & 15 & 18 & 4\\
Directory, Imports & 11 & 23 & 15 & 20 & 2\\
Directory+comments & 10 & 23 & -- & 20 & (4)\\
Comments & 3 & 6 & -- & 5 & (4)\\
\midrule
\multicolumn{6}{@{}l}{\emph{Outside \texttt{ToMathlib/}}: 1{,}293 theorems; 12 transfers (7 PRs), 19 GT1, 10 flagged}\\
\textbf{LeanMine} & 9 & 11 & 6 & 17 & 9\\
Imports & 6 & 6 & 3 & 6 & 0\\
Directory & 0 & 0 & 0 & 0 & 0\\
Comments, Directory+comments & 3 & 3 & 2 & 6 & (10)\\
\bottomrule
\end{tabular}
\caption{Rankings inside and outside the designated folder in the Carleson project. Inside the folder, Directory and Imports agree. Outside it, Directory orders theorems by proof length within each coverage class, and the two methods using comments agree. Counts in parentheses use the comments supplied to the ranking. The PRs column counts the distinct pull requests represented among the transfers found. A dash indicates a count we did not compute. We chose the split after inspecting the initial results.}
\label{tab:strata}

\end{table}

Five of the twelve transfers outside \texttt{ToMathlib/} appeared in LeanMine's first 100 suggestions for the whole project.
When we counted the first 100 suggestions \emph{outside the folder}, LeanMine found eleven of the twelve and Imports found six.
The twelve transfers came from just seven pull requests.
The paired interval for the difference in the share found was $[0,100]$ percentage points.

Folder membership alone cannot explain this ordering.
Consider pairs consisting of a later transfer and a theorem with no recorded transfer, with both theorems inside the folder or both outside it.
On these pairs, LeanMine's empirical AUC exceeds $.8247$ (Appendix~\ref{sec:scoreboard}).
Other features shared by theorems in the same file may still contribute.

\subsection{A definitional extension in measure theory}\label{sec:pfr}

Let $\mu$ be a finite measure on a measurable space $X$ in which singletons are measurable.
Write $\rho\colon[0,\infty]\to\mathbb R$ for Mathlib's \lean{ENNReal.toReal}.
It takes each finite value to its real value and sends $\infty$ to zero.
PFR defines $\mu_{\mathbb R}(A)=\rho(\mu(A))$.
Its development contains both of the following statements for a finite set $s\subseteq X$.
\[
 \sum_{x\in s}\rho\bigl(\mu(\{x\})\bigr)=\rho\bigl(\mu(s)\bigr),
 \qquad
 \sum_{x\in s}\mu_{\mathbb R}(\{x\})=\mu_{\mathbb R}(s).
\]
The second formulation uses the project definition \lean{MeasureTheory.Measure.real}.
Expanding $\mu_{\mathbb R}$ gives the first equality with the same parameters.
Lean recognizes the two conclusions as definitionally equal, so the project proves the second theorem by applying the first.\footnote{See \href{https://github.com/teorth/pfr/blob/30d2b368c0e3/PFR/ForMathlib/MeasureReal.lean}{\texttt{PFR/ForMathlib/MeasureReal.lean}} at the cutoff, lines 42--46, 93 and 336--339. The two declarations have final names \lean{sum_toReal_measure_singleton} and \lean{sum_realMeasure_singleton}.}

Only the first statement is pure in the sense of Section~\ref{sec:ambient}.
Naming the shared operation adds a project reference to the second statement.
Under v1 that reference counts against the lemma, even though the mathematical claim is the same.

\paragraph{The PFR benchmark.}
We tested v1 on PFR from commit \texttt{30d2b36} on 8 November 2024 (Lean v4.14.0-rc1, Mathlib \texttt{88fac4f}) through 205 commits to \texttt{33488bf} in December 2026.
Later cutoffs leave fewer than ten transfers.
The Lean implementation read 982 theorems.
Excluding 302 that depend on \lean{sorry} left 680.
Of these, 550 were in \texttt{PFR/ForMathlib/} or \texttt{PFR/Mathlib/}, 161 were in modules importing only Mathlib and one had a transfer comment.
Stage~3 found proofs for 22 theorems in the project environment. Only two of those theorems passed the separate check for a proof using Mathlib alone.

The automatic rule of Appendix~\ref{app:outcome} identified 94 transfers, 80 by full name.
All but one were inside the folders.
We did not adjudicate the matches.
The parser recognized 921 of 982 cutoff names (93.8\%) and treated missed names as negatives.
For the pull-request analysis we used the first recorded match for each theorem. This gives 21 groups, an approximate count of distinct pull requests because four matches identify a later file split.

\begin{table}[!htbp]
\centering\footnotesize
\begin{tabular}{@{}lrrrrrrr@{}}
\toprule
 & \multicolumn{4}{c}{transferred theorems (94)} & \multicolumn{3}{c}{pull requests (21)}\\
\cmidrule(lr){2-5}\cmidrule(l){6-8}
ranking & @50 & @100 & @200 & AUC & @50 & @100 & @200\\
\midrule
\textbf{LeanMine} & 12 & 18 & 26 & .456 & 10 & 14 & 20\\
Directory & 28 & 59 & 77 & .835 & 5 & 10 & 12\\
Imports & 27 & 59 & 77 & .821 & 5 & 10 & 12\\
Directory+comments & 27 & 59 & 77 & .833 & 5 & 10 & 12\\
Comments & 1 & 2 & 10 & .360 & 1 & 1 & 7\\
proof length & 1 & 2 & 8 & .376 & 1 & 1 & 6\\
\bottomrule
\end{tabular}
\caption{PFR transfers to Mathlib, 680 theorems at the cutoff, documentary labels without hand adjudication. A pull request counts as found at $k$ if one of its transferred theorems is among the first $k$. The baselines are those of Section~\ref{sec:carleson}, with PFR's two folders in place of \texttt{ToMathlib/}.}
\label{tab:pfr}
\end{table}

A single pull request (\#23943) accounts for 64 of the 94 PFR transfers.
It introduced \lean{MeasureTheory.Measure.real} into Mathlib together with its supporting lemmas.
Of the 64 transferred theorems, 59 mention this definition.
In the \href{https://leanprover-community.github.io/archive/stream/287929-mathlib4/topic/Probability.20Measure.20Type.20in.20Mathlib.html}{discussion announcing the pull request}, S\'ebastien Gou\"ezel cited its use in both PFR and the Carleson project as the reason to include it in Mathlib.
Directory and Imports favor their module because it sits in \texttt{ForMathlib/} and imports only Mathlib.
The original LeanMine ranking penalizes the same results because they depend on a project definition.
In all, 67 of 94 transfers mention a project constant.
The one-step search also flagged eight later transfers in the project environment. Under v1 this flag lowers their rank even when the proof uses a project declaration.

The comparison depends on what we count (Table~\ref{tab:pfr}).
The first 100 suggestions contain 18 transferred theorems for LeanMine and 59 each for Directory and Imports.
Yet LeanMine's 18 theorems came from 14 of the 21 pull requests, while each baseline's 59 came from only ten.
Among the first 50 suggestions, LeanMine reached ten pull requests and each baseline reached five.
The intervals are wide because one module accounts for two thirds of the documented transfers.
Resampling modules gives intervals of $[-63.0,+27.3]$ percentage points for LeanMine's recall minus Directory's at 100 and $[-.54,+.18]$ for the AUC difference.
Resampling pull requests gives $[-4.8,+42.9]$ percentage points for the difference in the share of requests found at 100.

We removed the 64 transfers in pull request \#23943 as a post hoc check.
Among the remaining 30 transfers, LeanMine finds 15 at rank 100 and Directory, Imports and Directory+comments find 13 each (interval against Directory $[-13.6,+34.8]$ percentage points).
Its AUC is .658 against .580, .547 and .579, respectively (intervals $[-.01,+.21]$, $[+.01,+.27]$ and $[-.01,+.21]$).
The reversal shows how strongly one decision can influence a theorem count.
With just one transfer outside the designated folders, PFR offers little evidence about ranking theorems outside them.

After seeing the PFR results, we revised how the ranking treats portable definitions.
To test the revised rule on PFR, we fitted its weights using only the Carleson project. Its first 100 PFR suggestions contained 64 of the 94 transfers, up from 18 with v1.
PFR had already informed the rule's design. For the later tests on new projects, we fitted the frozen v2 weights on both development projects (Sections~\ref{sec:v3} and~\ref{sec:rounds}).

\FloatBarrier
\section{Local and global dependence}\label{sec:locality}

\subsection{The contribution of statement support}\label{sec:ablations}

In PFR, counting project references in a statement worked against lemmas that moved together with a definition.
How much did the same rule help in the Carleson project, where almost all later transfers could already be stated in Mathlib's vocabulary?

We removed one criterion at a time from v1, keeping the others in the same order. To remove statement dependence completely, we dropped both $n_{\mathrm{sig}}$ and the redundant test for $n_{\mathrm{sig}}=0$.
When we dropped the preference for statements with fewer project references, the first 100 suggestions contained 10 later transfers instead of 20.
The paired 95\% interval for the resulting loss in recall (the share of the 52 transfers found) was $[1.7,37.9]$ percentage points.
Removing the count of project references in the proof left 13 transfers in the first 100.
Removing proof size left 17.
Only the loss from removing the statement criterion had an interval that excluded zero (Table~\ref{tab:ablation}).
The result also depends on how many suggestions a reviewer checks.
For example, dropping proof size increased $H_{50}$ from nine to twelve.

These comparisons show what each criterion contributes to v1 when the rest of the rule stays fixed.
Fitting a new ranking without that criterion could give a different result.
As PFR illustrates, a count that helps in one project can work against lemmas that move together with a definition.

\subsection{Dependence beyond the immediate support}\label{sec:negative}

The counts $|S_\sigma|$ and $|V_\sigma|$ tell us how many project declarations a theorem refers to directly.
Two theorems with few direct references might still rely, through those references, on the same long chain of earlier results.
On the eleven development projects we tested whether following these links improves the ranking (Table~\ref{tab:negative}).

\paragraph{Shuffling the references.}
We shuffled which declarations each theorem cited, keeping its numbers of Mathlib references and project references fixed.
For the method that spreads scores along these links (diffusion), AUC was .639 before shuffling and .638 afterwards.
We also tested each project in turn, choosing the ranking on the other ten.
Even when the selection procedure could add diffusion features, it chose v3 every time.
PageRank, transitive closure and spectral features likewise gave no consistent improvement under the selection rules in Appendix~\ref{app:variants}.

\paragraph{Interpretation.}
For this diffusion method, the two AUCs suggest that much of its predictive information comes from the reference counts preserved by shuffling.
Two rankings can have the same AUC and still put different theorems first.
We also scored one theorem at a time.
Whether shared references help identify families of lemmas that move together remains open.

\paragraph{Changing the scoring rule.}
The comparison also depends on how features are combined.
The best random forest on development data reached a mean AUC of .721 versus .717 for v3, but scored .599 versus .659 on Control~2 in a post hoc comparison.
Networks whose weights a language model wrote directly reached .729 versus .720 for v6 on 15 validation projects, with an interval of $[-.007,+.025]$ for the selected network's advantage.
The model that supplied the selected weights had already seen the validation labels during development. Some of the public transfer histories may also have appeared in its training data.
We report the selection history and the separate two-project control in Appendix~\ref{sec:wsp}.
These comparisons motivate the prospective test of frozen rankings.

\FloatBarrier
\section{The role of the formal presentation}\label{sec:discussion}

\subsection{A lemma and the theory to which it belongs}
The two examples of Section~\ref{sec:intro} exhibit complementary dependencies.
In the Carleson project, the proof of the discrete estimate uses the integral estimate.
Once the latter is available in Mathlib, this particular dependence of the proof on the project disappears.
In PFR it is the addition of a definition that simultaneously removes a dependence from the \emph{statements} of many theorems.
In both cases the reference library changes during the very process we seek to predict.

For a family $\mathcal F$, the union $\bigcup_{\sigma\in\mathcal F} S_\sigma$ collects the project declarations mentioned directly in at least one of its statements.
If every lemma uses the same definition, that definition appears once in the union.
Adding the individual support sizes counts it once per lemma.
Its repeated use may itself be a reason to adopt the definition.
On the eleven development projects, 34\% of transfers mention a project definition that itself moved to Mathlib.

\paragraph{When should two statements count as one candidate?}
With the same parameters, the two conclusions in Section~\ref{sec:pfr} become identical when we expand the project definition.
A ranking that counts distinct mathematical claims would therefore treat them as one candidate.
For a library maintainer, the two formulations can have different uses.
Mathlib may already contain the first, while the second supplies a lemma about the newly named operation.

\subsection{Consequences for the selection of lemmas}
When a project has a curated folder, its contributors have already performed part of the selection.
The evidence for a benefit from ranking is clearest for the ordering of a project as a whole.
In particular, the improvement over the import baseline persisted across all seven control projects without a designated folder.
For a maintainer who can inspect a hundred statements, the relevant measure is $H_{100}$.
We could not establish a gain over the import baseline at that budget.

One practical use is to check material outside an existing review queue.
The two estimates in the introduction belonged to the same module and reached Mathlib in a single pull request with two further variants.
One successful recommendation could therefore have brought all four to a reviewer's attention.
The number of transferred theorems and the number of distinct review decisions can differ substantially, as the PFR results demonstrate.

\paragraph{Coverage as a separate outcome.}
Regardless of its rank, a statement may already follow from the library.
For 326 of the 1{,}443 screened MathlibLemma lemmas, Lean verified that one application of a theorem from the project's version of Mathlib proves the statement.
A useful special case may still deserve its own name.
The proof shows the reviewer which existing result it follows from.
This evidence is available even for a corpus with no subsequent transfer history.
Reading the compiled files of a 175{,}187-module corpus took 384 seconds.
The more expensive coverage search used a selected subset of its theorems (Appendix~\ref{sec:audits}).

\subsection{Ranking lemmas in the same file}
A rule that gives every lemma in a file the same score can rank a project well if most transfers come from a few files.
It gives a reviewer no way to choose between two lemmas in the same file.
We studied that distinction in a separate experiment on moves \emph{within} Mathlib, where a lemma moved to a file that its old file imports, directly or indirectly.
In the two observation windows after the language model's stated training cutoff, a logistic regression using eight features of the Lean source scored .602 AUC overall and .517 when both lemmas came from the same file.
Given the statement, module and docstring, Claude Opus~5.5 scored .724 and .671, respectively.
The interval for its overall AUC gain over the regression was $[-.005,+.239]$.
The within-file values are descriptive.

These scores leave open whether the language model used mathematical content, naming conventions or documentation.
This experiment used Lean source and followed moves between Mathlib files.
Our tests of LeanMine used compiled projects and followed transfers into Mathlib, so their scores answer a different question.
Appendix~\ref{sec:mlmoves} gives the full comparison, including the open-weight model and controls.

\subsection{Limits of inference}\label{sec:limits}
\paragraph{What the labels miss.}
An upstreaming decision requires someone to notice, propose and review a result.
It also depends on what Mathlib already provides.
The theorem ranked first in the Carleson project was portable and remained local.
Conversely, four results counted as transfers after independent additions to Mathlib.
In such cases, the histories show that Mathlib acquired the result and the project removed its copy. They need not show that the result originated in the project.
A label of zero can mean that we missed a move or that the theorem was still waiting for review at the end of the study.
Only the Carleson project received two passes of individual review, and we did not check every theorem labeled zero.

\paragraph{Where the estimates apply.}
All 19 held-out projects built at the cutoff and had at least 15 automatically documented transfers each.
Several share contributors.
The intervals reflect variation across files within the projects we studied.
A project with few previous transfers may present a different ranking problem.
The three rounds tested successively frozen versions.
Once we inspected a set's results, subsequent use of that set to compare revised methods was exploratory.
Appendix~\ref{sec:failures} details additional limitations of the implementation.

\paragraph{What a maintainer gains.}
We measured how well the rankings anticipated recorded transfers.
To measure their value to maintainers, we would need to give reviewers the same number of suggestions from each method and record time spent, results accepted and subsequent use.
For example, pointing a reviewer to an existing Mathlib proof could save work even when the theorem never counts as a transfer in $H_{100}$.

\FloatBarrier
\section{Conclusions and open questions}\label{sec:future}

How much of a theorem's subsequent history is visible in its formalization?
The structure of the statement and proof, together with the organization of the project, helps identify results that later enter Mathlib.
The clearest gain over the file-import rule was in how often a later transfer ranked above a theorem with no recorded transfer.
For a reviewer checking the first hundred suggestions per project, the gain remains uncertain.

The PFR example suggests two questions.
First, suppose we fix a set of project definitions and count statements as one candidate when they agree after expanding those definitions.
How well can we predict transfers among these candidates?
Second, given a family of lemmas, can we find a small extension of Mathlib in which the whole family has natural statements and short proofs?

\paragraph{Prospective evaluation.}
On 10 and 11 December 2026 we recorded rankings for seventeen project snapshots with their SHA-256 digests.
The prospective evaluation can begin on 10 June 2027.
It will compare v3, v5, v6 and the networks with programmed weights against the registered baselines using outcomes that were unavailable when the rankings were fixed.

\begin{samepage}
\paragraph{Use of AI tools.}
We used Claude (Anthropic) for engineering, evaluation and parts of the manuscript.
Under our direction, Claude adjudicated labels for the Carleson project, implemented revised rankings and ran the held-out and exploratory evaluations.
We recorded the ranking protocols and their dates.
Claude also generated weights for the experiments in Appendix~\ref{sec:wsp}.
In the separate study of internal moves, Claude Opus~5.5 acted as a judge in isolated sessions without tools, files or memory.
We used ChatGPT (OpenAI) to revise the exposition, identify the two presentations of the PFR identity in Section~\ref{sec:pfr} and derive the conditional AUC bounds in Appendix~\ref{sec:scoreboard}.
Codex (OpenAI) assisted with editing the \LaTeX{} manuscript and preparing Figure~\ref{fig:leanmine-transfers}.
LeanMine itself runs without a language model.
\par\end{samepage}

\FloatBarrier
\appendix

\FloatBarrier
\section{LeanMine implementation and verification}\label{app:implementation}

\subsection{Stage 0: provenance and audit}

LeanMine streams every \texttt{.olean} file of the project with \lean{Lean.readModuleData}, in parallel and with memory freed after each module.
It also reads the split module files of recent toolchains.
The initial filter removes private names and selected compiler-generated declarations, including recursors, \texttt{casesOn}, equation and congruence lemmas, and \texttt{match\_} and \texttt{proof\_} auxiliaries.
A \emph{constant} in an expression refers to a named declaration such as \lean{Real.sqrt} or \lean{Finset.sum_comm}.
We write $\mathrm{consts}(e)$ for the set of constants that occur in a term $e$, and $\mathrm{type}\,\sigma$ and $\mathrm{proof}\,\sigma$ for the statement and recorded proof of a theorem $\sigma$.
Let $D_P$ be the set of declarations introduced by $P$.
For each theorem $\sigma$ of $P$, Stage~0 records the following quantities.
\begin{itemize}
\item \textbf{Signature provenance.}
$n_{\mathrm{sig}}(\sigma)=|\mathrm{consts}(\mathrm{type}\,\sigma)\cap D_P|$, the number of project constants in the statement.
$\sigma$ is \emph{pure} if $n_{\mathrm{sig}}(\sigma)=0$.
The three corpora for which we report purity use Mathlib and its dependencies as their mathematical library. The Carleson project also uses \texttt{checkdecls} to check blueprint references.
For a project that imports other mathematical libraries, $n_{\mathrm{sig}}=0$ rules out references to the project's own declarations. Certifying that the statement uses Mathlib alone also requires checking where the remaining declarations come from.
\item \textbf{Value dependencies.}
$n_{\mathrm{val}}(\sigma)=|\mathrm{consts}(\mathrm{proof}\,\sigma)\cap D_P|$, the number of distinct project constants that the proof term refers to directly.
It is a heuristic for portability.
It counts direct references only, and one of them can stand for a long chain of project definitions.
\item \textbf{Proof size.}
\texttt{ProofNodes}$(\sigma)$, the number of distinct subterms of the proof term, counted on the hash-consed term DAG and capped at 20{,}000 (Appendix~\ref{app:measurement} reports where the cap binds).
\item \textbf{Numeric glue.}
A statement is \emph{glue} if its conclusion is an inequality or a conjunction and its type contains a scientific literal, at least four natural literals $\ge 3$, two literals $\ge 10$ with the largest $\ge 50$, or any literal $\ge 1000$.
Such statements are usually bookkeeping steps with concrete constants.
The thresholds were set during development on grh-lean and Corpus~B and were not fitted to outcome labels (Section~\ref{sec:stage4}).
Table~\ref{tab:ablation}(b) shows what they flag.
Appendix~\ref{app:ablation} varies them.
\item \textbf{Axiom audit.}
The transitive axiom closure is computed with memoization, and \lean{sorryAx}, \lean{Lean.ofReduceBool} and any axiom other than \lean{propext}, \lean{Classical.choice} and \lean{Quot.sound} are flagged.
\end{itemize}

\subsection{Stage 1: retrieval gated on the conclusion}

Stage~1 finds, for each project theorem, the Mathlib theorems whose statements use the most similar constants.
The \emph{tokens} of a statement are the constants in its type, without Lean's core namespaces, without names generated by the compiler or for instances, and without a fixed stop list of about 300 ubiquitous names (logical connectives, equality, the number types, arithmetic and order operations, and basic structures such as continuity).
Let $N$ be the number of Mathlib theorems and, for a token $c$, let $\mathrm{df}(c)$ be the number of Mathlib theorems whose statement contains $c$.
We retain tokens occurring in at least one and at most $0.15N$ Mathlib theorem statements. Each retained token receives weight
\[
  w(c)=\log\frac{N+1}{\mathrm{df}(c)+1}+1,
\]
so that rare constants count more, as in the inverse-document-frequency weighting of text retrieval.
Each statement $\sigma$ becomes a vector $v_\sigma$ with one coordinate per token, equal to $w(c)$ if $c$ occurs in $\sigma$ and $0$ otherwise.
We normalize each nonzero vector to unit length. Its dot product with another normalized vector is their cosine similarity, which lies between 0 and~1 and equals~1 when the sets of retained tokens agree. An empty vector receives score zero.
For a project theorem $\sigma$ and a Mathlib theorem $\ell$ the score is
\[
  s(\sigma,\ell)=\mathbf 1\bigl[\mathrm{head}(\sigma)=\mathrm{head}(\ell)\bigr]\cdot
  \cos(v_\sigma,v_\ell),
\]
where $\mathrm{head}$ is the head constant of the conclusion after all binders, for example \lean{LE.le} for an inequality or \lean{Eq} for an equation.
The indicator, which we call the \emph{gate}, is 1 if the two heads agree and 0 otherwise.
The gate is the only Lean-specific part of the score.
Appendix~\ref{app:ablation} tests its effect.
For each project theorem, LeanMine retrieves up to 12 Mathlib theorems with matching conclusion heads and positive cosine similarity, in decreasing order of score. It uses an inverted index with a sparse accumulator.
For corpora with hundreds of thousands of queries, an optional C++ backend computes the same score in cache-sized tiles.

\subsection{Stage 2: grouping similar statements}

Stage~2 groups project theorems with very similar statements, so that a reviewer can look at them together.
It builds the vectors of Stage~1 with $N$ and $\mathrm{df}$ counted over the project's theorems instead of Mathlib's, and with no frequency cutoff, and it compares project theorems with each other by $\cos(v_\sigma,v_{\sigma'})$, without the gate.
Two theorems from different modules are \emph{neighbors} if this cosine is at least a threshold $\theta$ (default $0.95$).
A \emph{group} is a set of theorems connected by chains of neighbors.
If $\sigma_1$ and $\sigma_2$ are neighbors, and so are $\sigma_2$ and $\sigma_3$, all three are in one group, even when $\sigma_1$ and $\sigma_3$ are not neighbors.
In graph terms, the groups are the connected components of the graph whose edges join neighbors.
LeanMine computes them with a union--find data structure.
It reports the share of theorems with at least one neighbor and the number of groups.
Stage~2 does not change the ranking.
A high cosine means that two statements use largely the same constants, and Appendix~\ref{sec:neighbours} shows that such statements can still say different things.
A group is therefore a batch for review.

\subsection{Stage 3: one-step coverage by Mathlib}\label{sec:stage3}

For every project theorem $\sigma$ the candidate pool is the Stage-1 top 12 together with the Mathlib theorems that $\sigma$'s proof cites.
For each library theorem $\ell$ in the pool, LeanMine tests whether $\ell$ yields $\sigma$ in one step, that is, whether $\sigma$ follows by applying $\ell$ to suitable arguments, taken from $\sigma$'s own variables and hypotheses.
The procedure has four steps.
\begin{enumerate}
\item Introduce the variables and hypotheses of $\sigma$ (its binders) as fixed local assumptions.
\item Replace the variables and hypotheses of $\ell$ by \emph{metavariables}, placeholders to be filled in, and \emph{unify} the two conclusions by finding values of the placeholders that make $\ell$'s conclusion identical to $\sigma$'s, unfolding only definitions that are marked as reducible (Lean's \emph{reducible transparency}).
\item Synthesize the remaining instance arguments, and assign each remaining hypothesis of $\ell$ to the first local hypothesis of $\sigma$ that unifies with it.
\item If no placeholder is left, abstract the local assumptions into a witness $\lambda\vec x.\,\ell\,\vec a$, and accept if its type is definitionally equal to $\sigma$'s.
\end{enumerate}
For example, let $\sigma$ be the statement $\forall x\in\mathbb R,\ 0\le x\to0\le x\cdot x$, with hypothesis $h:0\le x$, and let $\ell$ be Mathlib's \lean{mul_nonneg}, which states $0\le a\to0\le b\to0\le a\cdot b$.
Step~2 unifies $0\le a\cdot b$ with $0\le x\cdot x$ by setting $a:=x$ and $b:=x$.
Step~3 assigns both premises, now $0\le x$, to $h$.
The witness is \texttt{fun x h => mul\_nonneg h h}, which is what LeanMine's check returns on this pair.

The assignment in step~3 is greedy.
If several local hypotheses unify with a premise, the first is taken, and a later premise may then fail although another assignment would succeed.
Each check runs under a budget equivalent to \texttt{maxHeartbeats 25000} (15000 in the reference run on the Carleson project).
A timeout or an exception yields no witness, but LeanMine counts both per theorem and reports them, so a search that did not finish can be told apart from one that found nothing.
Pool targets that are absent from the Stage-3 environment are counted as well.
Running the test in both directions distinguishes three cases when at least one search succeeds.
A forward witness derives $\sigma$ from $\ell$.
A backward witness derives $\ell$ from $\sigma$.
We report mutual coverage if both searches succeed.
Failure in one direction leaves open whether an implication holds.
Appendix~\ref{sec:failures} gives a derivation that one step misses (Failure~3).
We have not measured the additional coverage of longer searches.

\paragraph{What a witness shows.}
The witness is checked by \lean{isDefEq} in MetaM.
The check runs in an environment that contains the project, so instance synthesis may use instances the project declares.
A witness therefore shows that the \emph{project environment} yields $\sigma$ from $\ell$ in one step.
To support the claim ``covered by Mathlib'', LeanMine replays every forward witness.
It first checks that the statement and the witness mention only constants from Mathlib and the packages Mathlib depends on (\texttt{Init}, \texttt{Lean}, \texttt{Std}, \texttt{Batteries}, \texttt{Aesop}, \texttt{Qq} and a few others).
An instance declared by the project would appear in the witness and fail this test.
It then sends the statement with the witness as proof to the kernel.
All named declarations in the statement and witness have now been traced to Mathlib or its dependencies. Their own definitions can in turn refer only to declarations already available there, so the kernel check also establishes the result over that version of Mathlib alone.
A backward witness uses the project theorem itself, so it is replayed through the kernel in the project environment.
Kernel errors and kernel timeouts are reported separately.
Across the corpora of Section~\ref{sec:carleson} and Appendix~\ref{sec:audits} the kernel accepted every witness it was sent (Appendix~\ref{sec:impl}).
The first test does reject some witnesses of statements that Mathlib can express, because instance synthesis took an instance that the project declares.
In particular, 12 covered theorems of grh-lean and 110 of Corpus~B have only such witnesses.
Mathlib may supply another instance for some of them, which the check does not try, so we count them as covered in the project environment but not by Mathlib.

\paragraph{Unused hypotheses.}
Stage~3 also runs a detector for unused \texttt{Prop} hypotheses.
It walks the statement's binders and the proof's $\lambda$-abstractions in parallel, opens each binder as a local hypothesis before it examines the next, and counts a \texttt{Prop} hypothesis as unused if the rest of the proof never refers to it.
Opening the binders matters for hypotheses whose type depends on earlier binders.
For example, in \texttt{(P : Prop) -> P -> True}, the first argument is a proposition and the second is a proof of it. When the proof ignores both arguments, the corrected detector counts one unused proof hypothesis. The earlier version missed it.
The detector stops at the first binder that the proof does not abstract with a $\lambda$ (for example, an $\eta$-contracted proof, which is written as a function $f$ instead of $\lambda x.\,f\,x$) and after 64 binders, so its counts are lower bounds.
On the corpora of Appendix~\ref{sec:audits} the fix changes the counts by at most two.

\paragraph{Constants.}
The fixed settings include the stop list and the document-frequency cutoff (15\%) of Stage~1, the pool size (12), the Stage-2 threshold $\theta$, the glue thresholds, the caps on $n_{\mathrm{val}}$ (50) and \texttt{ProofNodes} (20{,}000), and the heartbeat budget of Stage~3.
They are design choices, set during development on grh-lean and Corpus~B (Appendix~\ref{sec:corpora}) before we built the benchmark for the Carleson project, and they were not changed for it.
None was fitted to outcome labels.
Appendix~\ref{app:ablation} varies the cutoff, the pool size, the glue thresholds and the caps one at a time on the Carleson project.
Within the ranges tried, at most two theorems enter or leave the first 100 when we vary a single setting.
We did not vary the stop list or the heartbeat budget, and $\theta$ affects only the groups of Stage~2, not the ranking.

\subsection{Implementation}\label{sec:impl}

LeanMine is a Lake package with no dependencies beyond Lean (\texttt{lake exe leanmine}).
Stage~3 imports the needed modules, with environment extensions, into a live MetaM session.
Stages run in parallel tasks.
The tables for the Carleson project in Section~\ref{sec:carleson} and the Corpus~B census were first produced with a Python/C++/Lean reference pipeline that computes the same quantities, and we keep its features there so that the baselines, which reuse them, stay comparable.
We checked the pure-Lean implementation against it as follows.
\begin{itemize}
\item Stages 0, 2 and 4 agree on all integer outputs for the Carleson project (at HEAD), PFR and PNT+.
\item Stage-1 scores at the cutoff for the Carleson project differ by at most $5\cdot10^{-4}$, the rounding of the stored reference.
\item Stage-3 verdicts agree on 1{,}301 of 1{,}302 grh-lean theorems.
The reference certified 30 and LeanMine 29.
The one disagreement is a non-theorem target that LeanMine filters out.
Table~\ref{tab:ablation} quotes the reference numbers.
\end{itemize}
\texttt{.olean} files can be read only by the toolchain that wrote them, so we build the tool from one source under each corpus's toolchain (v4.14.0-rc1, v4.22.0-rc2, v4.25.0-rc2, v4.33.1 and v4.35.0).
Older toolchains need a few renamed API calls, which a script applies.
With these builds we ran the tool end to end on the cutoff versions of the Carleson project and PFR, MathlibLemma and grh-lean.
On Corpus~B its Stage-3 code runs inside the coverage check of Appendix~\ref{sec:corpusb}.
\begin{itemize}
\item \textbf{Carleson project at the cutoff} (v4.22.0-rc2).
The tool reads 2{,}216 theorems, including 2{,}197 of the 2{,}199 eligible ones (it skips two whose names begin with an underscore) and 19 that the benchmark excludes because they depend on \lean{sorry} or are the worked example.
On the 2{,}197, purity agrees for all, $n_{\mathrm{sig}}$ for 2{,}194, the glue flag for 2{,}167 and coverage for 2{,}181.
$n_{\mathrm{val}}$ and \texttt{ProofNodes} agree for 72\% and 71\%.
Most \texttt{ProofNodes} differences are a few nodes.
The tool finds 18 theorems covered against the reference's two.
Three of the extra 16 are among the nine theorems our adjudication found already in Mathlib at the cutoff (Section~\ref{sec:carleson}), and none is a documented transfer.
Importing all modules jointly fails under v4.22.0-rc2 (a declaration in the Carleson project \lean{slice} clashes with a Mathlib tactic module), so the tool falls back to the project's modules and their imports. 1{,}413 of 184{,}048 pool targets are outside that closure and are counted as unchecked.
The tool's own ranking shares 85 of its first 100 theorems with the reference ranking, and gives 21 documented transfers in 16 pull requests at rank 100 (AUC .925) against 20 in 14 (AUC .922) for the reference.
\item \textbf{MathlibLemma and PFR.}
Appendix~\ref{sec:mathliblemma} reports MathlibLemma on v4.25.0-rc2.
Section~\ref{sec:pfr} reports the PFR cutoff on v4.14.0-rc1.
\item \textbf{Replay and timeouts.}
The kernel accepted every witness we submitted.
Forward witnesses passed the Mathlib-only check 18 times on the Carleson project, 356 on MathlibLemma, 2 on PFR and 15 on grh-lean.
The corresponding counts of backward witnesses replayed in the project environment were 20, 142, 22 and 22.
A project constant in the statement ruled out 2 forward witnesses on the Carleson project, 20 on PFR and 125 on grh-lean.
Typically the witness applied a general Mathlib lemma to project terms.
A further 17 witnesses for 12 grh-lean theorems used instances declared by grh-lean (Appendix~\ref{sec:stage3}).
We report Corpus~B separately in Appendix~\ref{sec:corpusb}.
One-step checks timed out three times on the Carleson project, seven on MathlibLemma, once on Corpus~B and never on PFR or grh-lean.
\end{itemize}

All timings in this paper were measured on one workstation with an AMD Ryzen 5 7600X (6 cores) and 32\,GB of RAM.
On it the pure-Lean Stage~1 matches 94{,}200 statements against 258{,}000 Mathlib theorems in 58\,s, and Stage~2 on the same statements takes 51\,s.

\FloatBarrier
\section{Historical labels and retrospective comparisons}\label{app:labels}

\subsection{How we identified transfers from the Carleson project}\label{app:outcome}

\paragraph{Outcome labels.}
We ask whether a cutoff theorem later left the project for Mathlib.
We followed the project's subsequent 330 commits, ending at \texttt{67e67bf} (4 December 2026), and the Mathlib history up to the commit each of them pins.
The transfer decisions use the repository histories and exclude similarity scores and ranks.
\begin{itemize}
\item \textbf{Removal.}
Parsing the source of every commit with namespaces, and following moves between files, we record whether and in which commit each cutoff theorem's full name disappears.
The parser finds 98.8\% of the cutoff \texttt{.olean} names.
\item \textbf{Mathlib evidence.}
For a removed theorem we look for a Mathlib declaration with the same full name, the same final name component, or a name that replaced it in the removing commit's diff, which is absent from the cutoff Mathlib and present in the Mathlib that the removing commit pins.
For each match we record the Mathlib commit and pull request that added it.
We check whether the message mentions the Carleson project and whether the contributors who made the Mathlib addition appear in the project's commit history.
\item \textbf{Adjudication.}
We pooled the first 100 theorems from each of the five structural rankings in Section~\ref{sec:baselines} with all theorems flagged by name matching or by the earlier automatic labels. This gave 386 distinct theorems, of which 245 remained in the Carleson project at the endpoint and counted as negatives.
The other 141 were adjudicated from the Git evidence, with the list sorted by name and without ranks.
An AI assistant (Claude) made the decisions under our direction, in two passes.
The second pass did not see the first pass's decisions, and it checked every item whose evidence on the sheet was inconclusive against the Git histories.
The passes agreed on the class of 137 of the 141 theorems (Cohen's $\kappa=0.95$) and on transfer or not for 140 ($\kappa=0.98$).
Of the six disagreements in class or pull request, three were errors of the first pass, one of which missed a transfer.
We settled all six from the Git evidence.
\item \textbf{Lean check.}
Every decision that claims a Mathlib match was then checked in Lean.
For the nine theorems labeled as already in Mathlib, the statement from the Carleson project is proved in the cutoff environment from the Mathlib lemma that the label names.
For 50 of the 52 documented transfers, the corresponding statement from the project, elaborated against the later Mathlib $T_1$, is proved from the Mathlib lemma that the label names.
We obtained 44 proofs in one tactic step and six with a short adapter proof (a reordered hypothesis, a derivative given as \lean{HasDerivAt} instead of \lean{DifferentiableAt}, and similar adjustments).
Every proof is checked by the kernel, uses the named lemma and uses no declaration from the Carleson project.
None of the transfers' Mathlib lemmas existed in the cutoff Mathlib.
The check found two errors that both passes had made.
For two scaling lemmas the Mathlib namesake needs a normed ring of scalars, which $\mathbb{R}_{\ge0}$ is not, and the project kept its copies under new names (they are now negatives).
Two convolution bounds that Mathlib pull request 41557 records as ``upstreaming from Carleson'' were restated there with a factor $\|L\|$ in place of the project's hypothesis on $L$, so the Mathlib statements do not imply the original bounds.
We keep them as transfers on the documentary evidence.
The check cannot find a missed transfer.
The second pass's search of the Git histories found one.
\end{itemize}
We count 52 \emph{documented transfers}.
Of these, 48 came through a pull request that mentions the Carleson project or was submitted by one of its contributors (one of these, \lean{IntegrableOn.sub}, was added for another application) and four through an independent Mathlib addition that replaced the project's copy.
The 52 transfers came from 28 pull requests. At the cutoff, 40 of the transferred theorems were in \texttt{ToMathlib/} and 12 were outside it.
Theorems removed because the cutoff Mathlib already had them (nine among the adjudicated ones) are negatives.
Counting the nine as positives changes no conclusion at rank 100, and over the whole list it makes the AUC difference against the Imports baseline just resolved ($[+.001,+.20]$).
We could not match 19 further removals whose commits mention Mathlib.
We counted them as negatives.
None appeared in the first 100 of any ranking. Relabeling them could change AUC and the denominator of recall, but the number of transfers found in the first 100 would stay the same.
A reusable theorem that was never moved, or is still waiting at the endpoint, counts as negative.

We also evaluated two earlier automatic labeling rules.
\textbf{GT1} marked a theorem that disappears from the project and appears in the later Mathlib $T_1$ of Table~\ref{tab:corpora}, matched by name or by gated cosine $\ge0.85$ while scoring below $0.85$ against the cutoff Mathlib (76 positives).
\textbf{GT2} added theorems removed in commits whose messages indicate upstreaming (162).
The documentary labels show substantial disagreement.
Of the 76 GT1 positives, 32 are not transfers (25 are still in the Carleson project at the endpoint, matched by final name components, after a file move that GT1 did not follow, or under a new name, four were removed without a Mathlib counterpart, and three were already in Mathlib at the cutoff), and GT1 misses eight transfers that were renamed or restated on the way into Mathlib.
GT1's cosine branch also used LeanMine's own retrieval score.
Reporting GT1 alongside the documentary labels shows the sensitivity to this choice.

\subsection{Case study: the outside-folder hits}\label{sec:case}

\begin{table}[!tbp]
\centering\footnotesize
\begin{tabular}{@{}L{0.07\textwidth}L{0.3\textwidth}L{0.42\textwidth}L{0.13\textwidth}@{}}
\toprule
rank & cutoff theorem & evidence & verdict\\
\midrule
18, 22, 244, 345 & \lean{intervalIntegral_pow_mul_exp_neg_le}, \lean{sum_Ico_pow_mul_exp_neg_le}, \lean{sum_Iic_pow_mul_two_pow_neg_le}, \lean{sum_Iic_pow_mul_exp_neg_le} & module imports only two Mathlib modules; removed in project commit \texttt{7459675}, whose message records the transfer in Mathlib PR 37597 & transfer; four declarations, one PR\\
97, 99 & \lean{exists_ne_zero_of_integral_ne_zero}, \lean{exists_ne_zero_of_setIntegral_ne_zero} & under \texttt{-- TODO: PR both versions to Mathlib} at the cutoff; moved into \texttt{ToMathlib/} on 18 July 2025 (\texttt{61b75ff}); upstreaming note in \texttt{9ac500b} cites Mathlib PR 37568 (partial); local copies removed in \texttt{7a0ea9d} & transfer; two declarations, one PR\\
36 & \lean{fourierCoeff_eq_fourierCoeff_of_aeeq} & removed in \texttt{d75f543} as a copy of Mathlib's \lean{fourierCoeff_congr_ae}, from Mathlib PR 30023 & independent addition\\
113 & \lean{Real.volume_uIoc} & added to Mathlib in PR 30344, a mean value theorem, by a contributor who does not appear in the Carleson project's commit history; the local copy removed at the next Mathlib bump (\texttt{6dfb059}) & independent addition\\
124 & \lean{IntegrableOn.sub} & added to Mathlib in PR 36855 by a contributor to the Carleson project, for another application; removed in project commit \texttt{12fb202} (``delete upstreamed lemmas'') & transfer by our rule; direction not established\\
173, 174 & \lean{HasCompactSupport.sub}, \lean{HasCompactMulSupport.div} & under \texttt{/- PR after HasCompactMulSupport.inv' -/} at the cutoff, a note our comment pattern misses; moved into \texttt{ToMathlib/} (\texttt{a2d6dcd}); added to Mathlib in PR 27324 by a contributor who does not appear in the Carleson project's commit history; the local copies removed at the next bump (\texttt{eeae180}) & independent addition\\
57 & \lean{ENNReal.mul_div_mul_comm} & under \texttt{-- TODO: PR to Mathlib}; the cutoff Mathlib already had a stronger version with disjunctive hypotheses & already in Mathlib; false positive\\
91, 96, 165, 338, 401 & \lean{ENNReal.rpow_lt_rpow_of_neg}, \lean{rpow_le_rpow_of_nonpos}, \lean{rpow_le_self_of_one_le}, \lean{rpow_le_rpow_iff_of_neg}, \lean{rpow_lt_rpow_iff_of_neg} & \texttt{ENNReal} versions, moved into \texttt{ToMathlib/Misc.lean} on 18 July 2025 (\texttt{61b75ff}) and still there at the endpoint; labeled by leaf-name matches to the \texttt{Real} and \texttt{NNReal} versions, which the cutoff Mathlib already had & label errors\\
\bottomrule
\end{tabular}
\caption{GT1 hits among the first 100 candidates outside the folder. All six Imports hits are among the 17 LeanMine hits. Transfers through pull requests linked to the Carleson project and independent additions both count as positives. Statements already in Mathlib at the cutoff or still in the project count as negatives. Ranks refer to the full LeanMine list. Pull request numbers refer to \texttt{leanprover-community/mathlib4}.}
\label{tab:case}
\end{table}

Table~\ref{tab:case} gives the final classification of the 17 GT1 hits in LeanMine's first 100 suggestions outside the folder.
Eight lie in LeanMine's full top 100.
Five of those are documented transfers, four of them through two pull requests linked to the Carleson project.
These four show two ways in which a folder-blind ranking can be useful.
Two of them, ranks 97 and 99, carried an explicit upstreaming comment at the cutoff.
LeanMine recovered that judgment from compiled terms alone.
The other two came from a module that imports only Mathlib, filed under the part of the project that used it.

The sum bound in~\eqref{eq:carleson-sum}, \lean{sum_Ico_pow_mul_exp_neg_le}, appears in the \href{https://github.com/fpvandoorn/carleson/blob/cf5e2782868a/Carleson/Discrete/SumEstimates.lean}{Carleson project source} at \path{Carleson/Discrete/SumEstimates.lean}.
It reached Mathlib in pull request 37597 along with its integral companion and two variants over \texttt{Finset.Iic} that ranked 244th and 345th.
The five false matches in the last row moved into \texttt{ToMathlib/Misc.lean} nine days after the cutoff.
They were still there at the endpoint.
All five therefore record a change of intent or organization without a completed transfer.

\subsection{Uncertainty and sensitivity to labels}\label{sec:scoreboard}

\paragraph{Conditional ranks in the Carleson project.}
Consider all pairs consisting of one documented transfer and one theorem with no recorded transfer.
Let $w$ be the fraction of these pairs with both theorems inside \texttt{ToMathlib/} or both outside it, and let $A_{\rm same}$ be the AUC on those pairs.
Their contribution to the overall error $1-A$ gives $1-A_{\rm same}\leq(1-A)/w$.
With $w=50{,}012/111{,}644$ from Table~\ref{tab:strata} and $A\geq .9215$ allowing for rounding, this gives $A_{\rm same}>.8247$.
For the theorems outside the folder, the lower sum for the empirical ROC curve using ranks 50 and 100 gives $A_{\rm out}\geq 13{,}544/15{,}372>.881$.
Both bounds follow directly from the observed ranks.

\begin{table}[!htbp]
\centering\footnotesize
\begin{tabular}{@{}L{0.22\textwidth}cccc L{0.17\textwidth}@{}}
\toprule
measure & LeanMine & Directory & Imports & Dir.+comments & reading\\
\midrule
\multicolumn{6}{@{}l}{\emph{Carleson project, documentary labels}}\\
transfers @100 (52) & 20 & 23 & 23 & 22 & not resolved\\
 & & {\scriptsize$[-36.9,+20.0]$} & {\scriptsize$[-43.8,+12.7]$} & {\scriptsize$[-41.0,+19.2]$} & \\
pull requests @100 (28) & 14 & 15 & 14 & 14 & not resolved\\
 & & {\scriptsize$[-28.6,+17.9]$} & {\scriptsize$[-21.4,+17.9]$} & & \\
transfers AUC & .922 & .783 & .827 & .822 & ahead of Directory\\
 & & {\scriptsize$[+.02,+.27]$} & {\scriptsize$[-.01,+.20]$} & {\scriptsize$[-.01,+.22]$} & \\
\multicolumn{6}{@{}l}{\emph{Carleson project, label-free}}\\
flagged @100 (14) & 8 & 2 & 1 & (11) & more; not resolved\\
 & & {\scriptsize$[0,+75]$} & {\scriptsize$[0,+75]$} & & \\
flagged AUC & .912 & .439 & .523 & (.970) & ahead of both\\
 & & {\scriptsize$[+.08,+.69]$} & {\scriptsize$[+.09,+.56]$} & & \\
\multicolumn{6}{@{}l}{\emph{Carleson project, outside \texttt{ToMathlib/}} (Section~\ref{sec:strata}, exploratory)}\\
transfers @100 (12) & 11 & 0 & 6 & 3 & ahead of Directory\\
 & & {\scriptsize$[+60.0,+100]$} & {\scriptsize$[0,+100]$} & {\scriptsize$[0,+100]$} & \\
pull requests @100 (7) & 6 & 0 & 3 & 2 & \\
flagged @100 (10) & 9 & 0 & 0 & (10) & more; not resolved\\
 & & {\scriptsize$[0,+100]$} & {\scriptsize$[0,+100]$} & & \\
\multicolumn{6}{@{}l}{\emph{PFR, documentary labels without adjudication} (Section~\ref{sec:pfr})}\\
transfers @100 (94) & 18 & 59 & 59 & 59 & not resolved\\
 & & {\scriptsize$[-63.0,+27.3]$} & {\scriptsize$[-56.1,+27.3]$} & {\scriptsize$[-61.6,+27.3]$} & \\
pull requests @100 (21) & 14 & 10 & 10 & 10 & not resolved\\
 & & {\scriptsize$[-4.8,+42.9]$} & {\scriptsize$[-4.8,+42.9]$} & {\scriptsize$[-4.8,+42.9]$} & \\
transfers AUC & .456 & .835 & .821 & .833 & not resolved\\
 & & {\scriptsize$[-.54,+.18]$} & {\scriptsize$[-.53,+.23]$} & {\scriptsize$[-.54,+.18]$} & \\
\multicolumn{6}{@{}l}{\emph{Carleson project, earlier GT1 labels (76 positives)}}\\
GT1 hits @100 & 21 & 20 & 20 & 21 & not resolved\\
GT1 AUC & .837 & .720 & .678 & .774 & ahead of Imports\\
\bottomrule
\end{tabular}
\caption{Transfers from the Carleson project and PFR. Each 95\% interval compares LeanMine with the baseline above it in percentage points of recall at 100 or in AUC. We resample modules except for the pull-request rows, where we resample pull requests. Parentheses after a measure give the number of transfers, pull-request groups or comment-flagged theorems used for that measure. An unresolved comparison has an interval containing zero. The label \emph{both} refers to Directory and Imports. Directory+comments reads the comments, so its flagged values, in parentheses, are not a test. Outside the folder the pull-request counts have no interval. The AUC lead over Directory is resolved only with the labels after the Lean check (Section~\ref{sec:carleson}).}
\label{tab:scoreboard}
\end{table}

\paragraph{Simplified controls.}
The intervals exclude zero against proof length, $[+14.5,+62.5]$, caller count, $[+14.0,+60.9]$, the $Q_1$ proxy, $[+2.6,+55.3]$, and \texttt{ProofNodes} alone, $[+16.4,+63.2]$.

\paragraph{Structural baselines.}
At rank 100 LeanMine finds 20 documented transfers from 14 pull requests, Directory 23 from 15, Imports 23 from 14 and Directory+comments 22 from 14.
The intervals are $[-36.9,+20.0]$, $[-43.8,+12.7]$ and $[-41.0,+19.2]$.
A bootstrap over pull requests gives $[-28.6,+17.9]$ against Directory and $[-21.4,+17.9]$ against Imports.
The three module-bootstrap intervals span roughly 60 percentage points of recall. Half that width corresponds to about 15 of the 52 transfers.
Over the whole list LeanMine's AUC is higher, .922 against .783, .827 and .822.
The interval for the difference excludes zero against Directory, $[+.02,+.27]$, but not against Imports, $[-.01,+.20]$, or Directory+comments, $[-.01,+.22]$.
The resolved difference rests on a small change in the labels.
The Lean check removed two transfers that LeanMine ranks below 1{,}300 because they are stated for a class defined in the Carleson project, and with the first-pass labels the interval was $[-.02,+.25]$.
On GT1 the interval against Imports excluded zero.
On the documentary labels it does not.

\paragraph{An exploratory combination.}
Putting Imports' 269 theorems first and ordering both groups by LeanMine's key gives 30 documented transfers at rank 100 and an AUC of .932 (interval for v1 recall minus the combined ranking's recall $[-49.1,0.0]$).
We formed this combination after inspecting the results.
This comparison is exploratory.

Inside the folder the point estimates favor the baselines, with wide intervals.
The interval for the difference in recall at rank 100 is $[-40.7,+21.4]$ against Directory and Imports and $[-40.7,+22.5]$ against Directory+comments.
Outside it, LeanMine's first 100 contain 11 of the 12 transfers, from six of the seven pull requests.
Imports finds six transfers from three requests, the comment baselines three from two, and Directory none.
Only the difference from Directory is resolved, with an interval of $[+60.0,+100.0]$ percentage points. Outside the folder, Directory uses proof length within each coverage class.
Against Imports and the comment baselines the interval is $[0,+100]$, because the 12 transfers lie in few modules.
With GT1 the interval against Imports had excluded zero.
The documentary labels remove that margin, because five of LeanMine's outside GT1 hits were label errors (Table~\ref{tab:case}).
Of LeanMine's 11 outside transfers, seven came through pull requests linked to the Carleson project and four through independent Mathlib additions.
For the flagged theorems the result is unchanged.
Outside the folder LeanMine's first 100 contain 9 of the 10, while Directory and Imports each contain none.
The interval against Directory and Imports is $[0,+100]$, because the ten lie in four modules.

\FloatBarrier
\section{Ablations and alternative ranking methods}\label{app:variants}

\subsection{Component and sensitivity analyses}\label{app:ablation}

How sensitive is v1 to each ranking criterion?
Table~\ref{tab:ablation} has two parts.
Part~(a) removes one ranking criterion at a time on the Carleson benchmark. The statement criterion comprises both the project-reference count and the test for a zero count.
Part~(b) tests the remaining components on the datasets where they act.
The simplified controls of Table~\ref{tab:carleson} are not ablations, because each changes several components at once.

\begin{table}[!htbp]
\centering\small
(a) One-component ablations of the Stage-4 key, Carleson project at the cutoff (2{,}199 theorems).\\[3pt] {\setlength{\tabcolsep}{3.5pt}%
\begin{tabular}{@{}lrrrrcrrr@{}}
\toprule
 & \multicolumn{5}{c}{documented transfers (52)} & +pre (61) & GT1 (76) & flagged (14)\\
\cmidrule(lr){2-6}\cmidrule(lr){7-7}\cmidrule(lr){8-8}\cmidrule(l){9-9}
key & @50 & @100 & @200 & AUC & interval at 100 & @100 & @100 & @100\\
\midrule
full key & 9 & 20 & 33 & .922 & -- & 25 & 21 & 8\\
$-$ coverage entry & 9 & 19 & 33 & .921 & $[0.0,+3.6]$ & 24 & 21 & 8\\
$-$ glue entry & 9 & 17 & 32 & .919 & $[0.0,+11.1]$ & 22 & 18 & 6\\
$-$ statement count and purity & 4 & 10 & 27 & .899 & $[+1.7,+37.9]$ & 13 & 12 & 4\\
$-$ $n_{\mathrm{val}}$ entry & 8 & 13 & 22 & .900 & $[-9.1,+40.4]$ & 15 & 12 & 0\\
$-$ \texttt{ProofNodes} entry & 12 & 17 & 30 & .926 & $[-24.7,+22.2]$ & 21 & 15 & 9\\
\texttt{ProofNodes} $\to$ proof lines & 7 & 19 & 33 & .923 & $[-14.6,+10.5]$ & 21 & 19 & 9\\
$n_{\mathrm{val}}$ uncapped & 9 & 20 & 33 & .922 & $[0.0,0.0]$ & 25 & 21 & 8\\
\bottomrule
\end{tabular}}
\\[8pt] (b) Components tested on other datasets.\\[3pt]
\begin{tabular}{@{}L{0.2\textwidth}L{0.33\textwidth}L{0.39\textwidth}@{}}
\toprule
component & dataset & result\\
\midrule
Stage-1 conclusion gate & Mathlib $T_0\to T_1$: the 343 renames recorded as deprecated aliases, against 1{,}000 new $T_1$ theorems stated in $T_0$ vocabulary (fixed seed) & renames found in the top 12: 339 gated, 337 ungated; AUC for separating renames from new theorems .897 gated, .868 ungated\\
Stage-1 gate, for Stage 3 & grh-lean, 1{,}420 pure theorems; reference run & one-step relations found from a top-12 pool: 26 gated, 12 ungated\\
proof-body citations & same & gated pool with citations 30, without 26; citations alone 12, all one-way coverage\\
glue filter & Corpus~B subdomains; 18 hand-curated candidates (13 Corpus~B, 5 grh-lean) & flags 29/49, 10/27 and 2/18 statements in three numeric subdomains, 2 of 188 in four conceptual ones, none of the 18 curated\\
Stage-2 grouping & Corpus~B, 94{,}194 pure theorems & 44.5\% fewer review items at $\theta=0.95$ (52.9\% at $0.90$); not a quality test\\
\bottomrule
\end{tabular}
\caption{Ablations. Part (a) reports transfers from the Carleson project with 95\% bootstrap intervals for the recall difference at rank 100, full key minus ablated key, in percentage points (as in Section~\ref{sec:carleson}). Neither of the two covered theorems nor any of the 40 glue theorems was a documented transfer. Removing either criterion can only promote such theorems relative to the rest, so no resample can favor its removal. Both observed intervals start at zero.}
\label{tab:ablation}
\end{table}

\paragraph{Interpretation.}
\begin{itemize}[beginpenalty=10000]
\item \textbf{Statement provenance.}
Removing the statement count and its zero-count test lowers the transfers in the first 100 from 20 to 10, GT1 matches from 21 to 12 and comment-flagged theorems from 8 to 4.
Only this removal gives an interval for the loss in recall at 100 that excludes zero.
In PFR the same criterion penalizes lemmas that move with their shared definition (Section~\ref{sec:pfr}).
\item \textbf{$n_{\mathrm{val}}$ matters, with less certainty.}
Removing it lowers the transfers at rank 100 to 13, but the interval includes zero.
On the comment-flagged theorems the effect is the largest in the table.
None of the 14 remains in the top 100, because without $n_{\mathrm{val}}$ the key orders pure theorems by proof size alone, and the flagged theorems have short proofs.
\item \textbf{Glue and coverage matter little on the Carleson project.}
Only two theorems in the project are covered in the reference run at the cutoff.
Coverage matters more in corpora with many restatements, such as MathlibLemma (22.6\% covered, Appendix~\ref{sec:mathliblemma}).
The glue entry adds three transfers at rank 100, the coverage entry one.
\item \textbf{Proof size is not shown to be necessary.}
Without \texttt{ProofNodes}, the transfers at rank 100 fall from 20 to 17 but rise from 9 to 12 at rank 50.
Proof lines work about as well.
Removing the cap of 50 on $n_{\mathrm{val}}$ left all the results in Table~\ref{tab:ablation}(a) unchanged.
\item \textbf{The conclusion gate mainly helps verification.}
For retrieval, recall in the top 12 is close to saturated without the gate (337 against 339 renames).
The gate separates renames from new statements better (AUC .897 against .868), and it doubles the number of one-step relations Stage~3 finds in a fixed top-12 pool (26 against 12).
A gate on premises instead of the conclusion is marginally better at rank 1 (.977 against .974) and in MRR (.979 against .978).
We do not report best-$F_1$ values, because their thresholds were tuned on the evaluation set.
\item \textbf{Stage 2 reduces review volume.}
We did not test whether grouping improves ranking quality.
\end{itemize}

\paragraph{Sensitivity of the constants.}
We varied each constant on its own, keeping the others at their published values, and scored the ranking for the Carleson project with the documentary labels (reference: 20 transfers at rank 100 from 14 pull requests, AUC .922).
\begin{itemize}
\item \textbf{Stage-4 caps.}
With the $n_{\mathrm{val}}$ cap at 5, 10, 25, 100 or none, and the \texttt{ProofNodes} cap at 1{,}500, 3{,}000, 5{,}000 or 10{,}000 instead of 20{,}000, the first 100 are the same theorems.
The AUC moves by at most .0003.
\item \textbf{Glue thresholds.}
For an inequality or conjunction, the detector looks for a scientific literal, at least four natural-number literals of value 3 or more, at least two of value 10 or more with one at least 50, or any literal of value 1{,}000 or more.
A reimplementation reproduces its verdict on all 2{,}199 theorems.
Requiring three literals instead of four (62 glue theorems instead of 40), five or six (26, 21), three large literals with maximum 100 (37), or moving the single-literal threshold to 500 or 5{,}000 changes at most two of the first 100 and at most two of the transfers among them (20 become 18).
\item \textbf{Pool size and document-frequency cutoff.}
We reran the pure-Lean tool on the Carleson project at the cutoff with pools of 4, 8, 24 and 48 instead of 12, and with document-frequency cutoffs of 5, 10, 25 and 50\% instead of 15\%.
The cutoff changes no coverage verdict.
Pools of 4 and 8 lose 2 of the 18 covered theorems, pools of 24 and 48 add none, and the first 100 stay the same.
On the rename benchmark of Table~\ref{tab:ablation}(b) the 15\% cutoff removes no token, because the stop list already removes the ubiquitous constants.
Cutoffs of 10, 5 and 2\% remove 2, 6 and 22 tokens.
Rank-1 recall changes by at most one rename (334 against 333 of 343), and the AUC separating renames from all 3{,}900 new statements stays between .882 and .894.
\end{itemize}
The results for the Carleson project vary little over these ranges.

\subsection{Testing richer representations}\label{app:graph}

Between the rounds we tried richer uses of the compiled structure, among them the ideas that the literature on lemma mining and graph learning suggests.
Each was tested under a rule fixed before its numbers were computed.
A single signal had to reach an AUC of at least .55 in the same direction on at least 8 of the 11 development projects.
A change of the ranking was kept only if it raised one of the two measures without lowering the other, in nested leave-one-project-out estimates over the eleven development projects.
For each project, the model and its settings were chosen on the other ten.
Table~\ref{tab:negative} lists the results.

\begin{table}[!htbp]
\centering\footnotesize
\begin{tabular}{@{}L{0.37\textwidth} L{0.2\textwidth} L{0.34\textwidth}@{}}
\toprule
idea & test & result (v3: 287 / .717)\\
\midrule
learned scores (ridge logistic regression, pairwise ranking, monotone boosted trees) on
  compiled-code features: names, module paths, declaration metadata, a model of Mathlib-like
  statements & nested LOPO & 264 / .711\\
the same with Git history features (earlier upstreaming from the same module, authorship) & nested
  LOPO & 273 / .715\\
$k$ nearest neighbors, kernel regression, random forests on v2's features & nested LOPO & best
  291 / .721 (random forest), frozen as v5; on the controls 104 / .672 and 63 / .599, AUC lower
  than v3 on Control~2 (resolved)\\
dependency graph: PageRank, transitive closure, amortized upstreaming cost, proof structure &
  added to v2's score & best 266 / .706\\
heat diffusion, absorption and committor probabilities between Mathlib and project-specific
  constants & single signals, nested LOPO, randomized graphs & AUC .639 on the real graphs, .638 on
  degree-preserving randomized ones; nested: v3 chosen for every project\\
diffusion maps, spectral clusters, effective resistance, proof and similarity graphs, diffusion
  across projects & nested LOPO per family & best 288 / .716 and 293 / .701; ordering by spectral
  cluster 235 / .639\\
stochastic Allen--Cahn dynamics on the theorem graph, with a double well at ``reusable'' and
  ``project-specific'' & smoothing v2's score & at best .002 AUC above its input, median change
  $-.02$; the noise term helps nowhere\\
generative reconstruction of statements (co-occurrence walk, low-rank factorization) & masked
  Mathlib statements; as a feature & recovers a hidden constant first in 28\% of cases (frequency
  baseline 8\%); ranking 278 / .711\\
directory and definition signals for theories that move as a whole & single signals, added & best
  289 / .721, chosen after seeing the data; Matroid unchanged\\
statement relations from anti-unification (generalization, specialization, sibling) & single
  signals & AUC .551 on the Carleson project, .542 on PFR; used only as explanations\\
missing Mathlib statements predicted by analogy (one-constant transformations, filtered in Lean)
  & appearance in later Mathlib, one test window & 0.34\% appear, against 0.55\% for plain name
  substitution\\
\bottomrule
\end{tabular}
\caption{Alternative methods for predicting project-to-Mathlib transfers (transfers at rank 100 over the eleven development projects / mean AUC, unless stated). LOPO denotes leave-one-project-out evaluation.}
\label{tab:negative}
\end{table}

\subsection{Generated declarations (v6, post hoc)}\label{sec:v6}

On the development projects, 11.7\% of v3's first 100 theorems are not found by name in the source, against 6.3\% for Imports2.
Most are lemmas generated by attributes such as \texttt{@[simps]}, \texttt{@[ext]} and \texttt{@[reassoc]}, and copies made by \texttt{@[to\_additive]}.
They travel with the declaration that generated them, so they rarely move on their own, and the labels rarely count them. v6 moves them to the end of v3's list.
It recognizes them in the compiled files.
A theorem counts as generated if it has no declaration range, if its range starts inside a line (column greater than 0) and it is not a structure field, or if it shares its range with an earlier declaration of its module.
On the development projects this raises the transfers at rank 100 from 287 to 313 and the mean AUC from .717 to .743.

We froze v6 and scored it once on both controls.
Their labels had been opened for v3, so the result is post hoc.
On Control~1, v6 finds 105 transfers at rank 100 against v3's 99 (interval $[0,+13]$), with mean AUC .722 against .705 (interval $[+.006,+.028]$, resolved).
On Control~2 it finds 61 against 63, with AUC .658 against .659.
Both intervals against v3 include zero.
Compared with Imports2 on Control~2, v6 finds 61 transfers against 34 (interval $[+2,+49]$).
We made this comparison after inspecting the control results.
Control~2 also showed two weaknesses of the rule.
Its labels count \texttt{@[ext]} lemmas as transfers when their structure moves, and the column test also catches theorems whose declarations are indented in the source.
The prospective arm tests v6 on outcomes that do not exist yet.

\subsection{Networks with programmed weights}\label{sec:wsp}

A recent proposal lets a language model write the weights of a small neural network directly, without training~\cite{takehi2026wsp}.
The result is a fixed set of numbers that a reader can inspect, so a ranking built this way stays deterministic and needs no language model when it runs.
We asked whether such networks can replace v2's score.
Every network scores the theorems inside v3's frame (covered theorems last, then the folder tier), from 22 label-free features of the compiled project, normalized within the project.
\begin{itemize}
\item \textbf{Round~1.}
Claude Opus~5.5 specified three networks directly.
These were a linear formula (W0), a network of seven named units, such as ``API lemma'', ``boilerplate'' and ``core of a new theory'' (W1), and W1 with message passing between theorems of the same module and namespace (W2).
A network of W2's shape trained by gradient descent (G2) controls for how the weights were made.
\item \textbf{Round~2.}
Three fresh instances of the same model each wrote a network from the task description, then revised it after seeing diagnostics without labels. In the final round, each proposed three revisions using feedback from six practice projects.
For each instance we selected the network with the highest mean practice AUC among its four revised candidates. BE averages the three selected networks' standardized scores within each project.
Claude also wrote a larger network of 13 units (W3), and two variants trained the output layer on top of the programmed units (G3) or pruned a trained network (G4).
The arm with the best mean AUC on the 15 labeled projects outside the practice set was to be tested on Control~3, a new control selected by v3's rule with the window shifted by six months.
\end{itemize}
The model session that produced W0 to W3 had already seen development and control labels. The three fresh sessions that produced BE received labeled feedback only on the six practice projects.
Pretraining is a separate possible source of exposure. Anthropic lists June 2026 as the model's training-data cutoff.\footnote{\url{https://platform.claude.com/docs/en/models/opus-5-5/overview}} Many public transfers evaluated here, including all those in Controls~2 and~3, predate that cutoff. We do not know which repository histories were in the training data.
At prediction time the networks receive numerical features. The earlier exposure matters when the model chooses the weights. The prospective rankings were fixed before the transfers they will be evaluated on.
Table~\ref{tab:wsp} gives the results.

\begin{table}[!htbp]
\centering\footnotesize\setlength{\tabcolsep}{4.5pt}
\begin{tabular}{@{}l l c c c c c@{}}
\toprule
arm & weights made by & development & Control~1 & Control~2 & validation & Control~3\\
 & & (11) & (6) & (4) & (15) & (2)\\
\midrule
v3 & & 287 / .717 & 99 / .705 & 63 / .659 & 282 / .697 & 97 / .888\\
v6 & & 313 / .743 & 105 / .722 & 61 / .658 & 310 / .720 & 97 / .888\\
Imports2 & & 251 / .638 & 87 / .591 & 34 / .487 & 209 / .585 & 88 / .833\\
\midrule
W0, linear & Claude & 294 / .737 & & & & \\
W1, 7 named units & Claude & 297 / .733 & 113 / .744 & 67 / .670 & 317 / .726 & 97 / .897\\
W2, W1 with messages & Claude & 291 / .731 & 109 / .746 & 65 / .666 & & \\
G2, W2's shape & gradient descent & 296 / .703 & 119 / .699 & 69 / .511 & & \\
\midrule
W3, 13 units & Claude & & & & 314 / .729 & 96 / .901\\
BE, ensemble & 3 Claude instances & & & & 289 / .708 & 95 / .899\\
G3, programmed units & output trained & & & & 319 / .711 & 96 / .890\\
G4, pruned & trained, then pruned & & & & 277 / .645 & 91 / .877\\
\bottomrule
\end{tabular}
\caption{Networks with programmed weights. Each entry gives the sum of $H_{100}$ and the mean project AUC. G2 uses leave-one-project-out evaluation on the development projects. Validation covers the 15 projects outside the practice set (five development projects and both controls). Control~3 is descriptive. The model that wrote W0 to W3 had seen the development and control labels. The three model instances behind BE received feedback only on practice projects. Public transfer histories may also have appeared in the base model's training data.}
\label{tab:wsp}
\end{table}

\paragraph{Comparison with v6.}
On the development projects W1 finds 297 transfers at rank 100 with mean AUC .733, against 313 and .743 for v6.
On the 15 validation projects the selected W3 reaches .729, against .720 for v6 (interval for the difference $[-.007,+.025]$) and .697 for v3 ($[+.012,+.047]$, resolved).
The model instance that produced W3 had seen these labels.

\paragraph{Random-weight and shuffled-input controls.}
On the validation projects W3 is above all 200 random networks of its structure (median AUC .583) and above all 20 runs on inputs shuffled within each project (.565 to .594).
The frame alone, with every score zero, gives .524.

\paragraph{Transfer of trained weights.}
G2, trained on the development projects, falls to AUC .511 on Control~2, where the programmed W2 reaches .666.
BE reaches .708 after feedback on the practice projects, above v3 but below v6.
None of the three fresh model instances assigned a negative weight to the generated-declaration feature. Demoting generated declarations was the change that distinguished v6 from v3.

\paragraph{Control~3 and the prospective arm.}
Control~3 included only two projects, fewer than the three its protocol required for a primary test, so it is reported as descriptive.
W3 finds 96 transfers at rank 100 with AUC .901, against 97 and .888 for both v3 and v6, and no difference is resolved.
The primary test is the prospective arm, in which every network has ranked the 17 snapshots.

\FloatBarrier
\section{A separate benchmark of moves within Mathlib}\label{sec:mlmoves}

Language models could have encountered some of the public project histories during training.
To examine changes after a stated training cutoff we followed a different event, the relocation of a Mathlib lemma to a file earlier in the import graph.
The lemma then becomes available to files that import its new module, including files that do not import its old one.
The study uses Lean source, so it does not evaluate LeanMine's ranking of compiled projects.
Its sampling scheme also differs from that of the project benchmarks.

\subsection{Design}

\begin{figure}[!htbp]
\centering
\begin{tikzpicture}[
  md/.style={draw,rounded corners=2pt,align=center,font=\footnotesize,fill=blue!5,text width=2.9cm,minimum height=2.6em},
  imp/.style={-{Stealth[length=1.6mm]},gray,thin},
  yes/.style={-{Stealth[length=2.2mm]},very thick,green!45!black},
  no/.style={-{Stealth[length=2.2mm]},thick,dashed,red!65!black},
  lg/.style={right,black,font=\footnotesize,text width=5.0cm,align=left}]
\node[md] (D) at (0,3.1) {file that imports $A$};
\node[md,fill=yellow!15] (A) at (0,1.2) {old file $A$\\ lemma $\ell$ at $T_0$};
\node[md] (S) at (5.6,1.2) {unrelated file\\ (neither imports\\ the other)};
\node[md] (B) at (-3.6,-0.7) {$B$: a file that $A$ imports};
\node[md,dashed] (N) at (1.4,-0.7) {new file, created in the window; $A$ imports it};
\node[md] (C) at (-3.6,-2.6) {$C$: a file that $B$ imports};
\draw[imp] (D) -- (A);
\draw[imp] (A) -- (B);
\draw[imp] (B) -- (C);
\draw[imp] (A) -- (N);
\draw[yes] (A.west) to[bend right=30] (B.north);
\draw[yes] (A.south west) to[bend left=12] (C.east);
\draw[yes] (A.south east) to[bend left=25] (N.north east);
\draw[no] (A.north east) to[bend right=35] (D.east);
\draw[no] (A.east) -- (S.west);
\draw[-{Stealth[length=2mm]},gray] (-5.6,3.4) -- (-5.6,-3.0) node[midway,sloped,above,font=\footnotesize,black] {more basic};
\draw[imp] (3.6,0.05) -- +(0.7,0) node[lg] {imports, at $T_1$};
\draw[yes] (3.6,-0.75) -- +(0.7,0) node[lg] {$\ell$ enters the import closure\\ of $A$ \textbf{(moved)}};
\draw[no] (3.6,-1.6) -- +(0.7,0) node[lg] {downstream or sideways: left out};
\node[anchor=north west,font=\footnotesize,text width=5.3cm,align=left] at (3.5,-2.05)
  {$\ell$ still in $A$ at $T_1$: not moved.\\ Ten or more lemmas between the same two files: a split, left out.};
\end{tikzpicture}
\caption{How the direction of a move is decided (Appendix~\ref{sec:mlmoves}). Gray arrows are imports at the end of the window, from the importing file to the imported one. Files lower in the figure are more basic. The label depends only on the import graph and the size of the move.}
\label{fig:moves}
\end{figure}
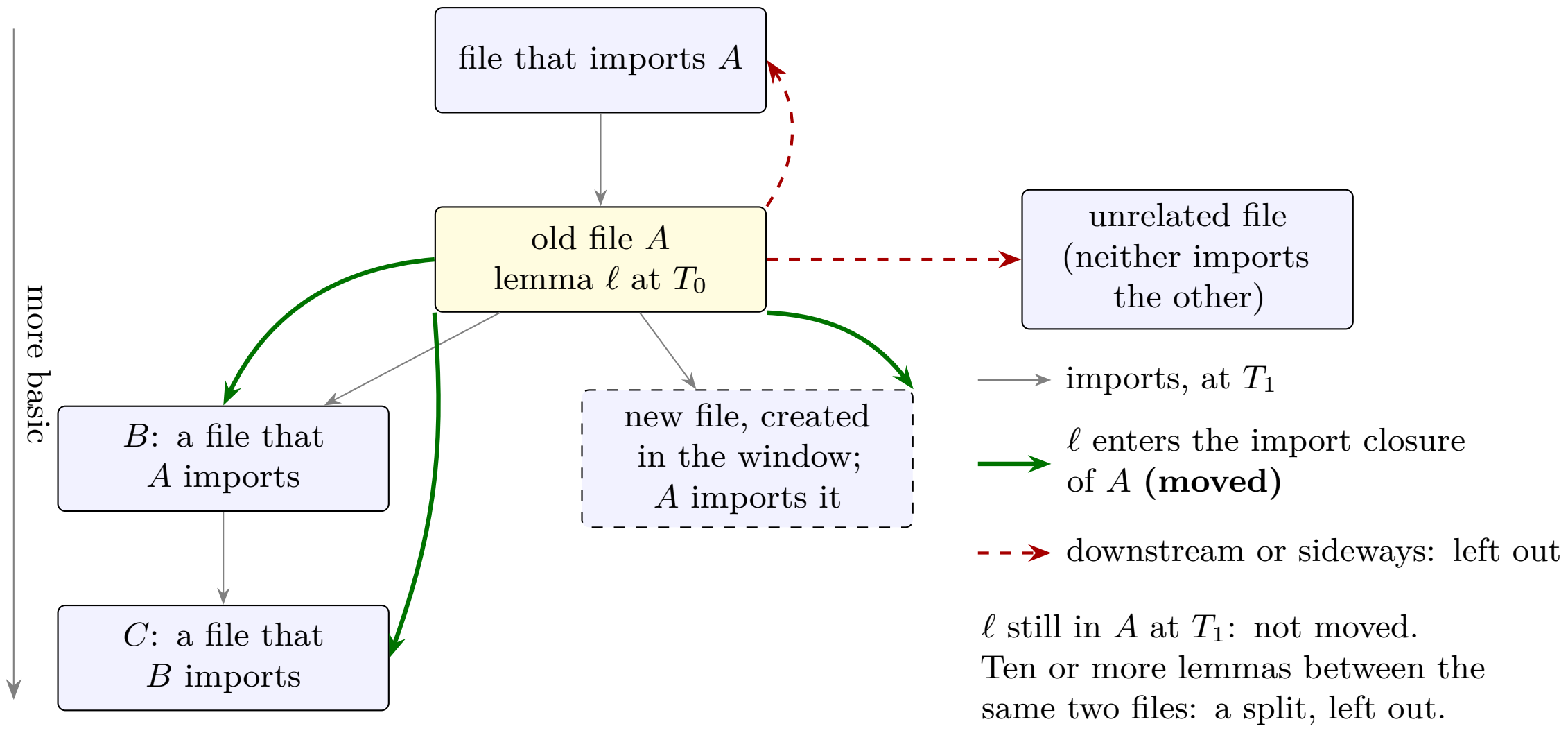

\paragraph{Corpus.}
We parsed monthly snapshots of Mathlib's master branch from July 2024 to December 2026.
A lemma's statement runs from \texttt{theorem} or \texttt{lemma} to \texttt{:=}.
We matched lemmas by full name.
A move counts if the old module still exists and, at the end of the window, imports the new module directly or transitively (Figure~\ref{fig:moves}).
Every module that imports the old module can then use the lemma.
We exclude moves of ten or more lemmas between the same two modules as likely file splits.
We also exclude downstream and sideways moves, renamings and deletions.

Across ten windows, 28{,}393 lemmas changed modules.
Of these, 1{,}772 qualified, 18{,}529 moved in bulk and 8{,}092 moved downstream or sideways.
Of the qualifying moves, 1{,}046 (59\%) went into a new file, such as \texttt{MeasureTheory.Measure.Dirac.Def}.
A move of this kind can reflect a small refactoring.

For each lemma that moved, we planned to sample three lemmas that stayed in the same module and three unmoved lemmas from across Mathlib.
The observed sample contains fewer than six comparison lemmas per moved lemma on average.
The seven development windows from July 2024 to April 2026 contain 7{,}639 lemmas (1{,}317 moved).
The three test windows from April to 4~December 2026 contain 2{,}450 lemmas (455 moved).

\paragraph{Methods.}
Table~\ref{tab:mlmoves} lists them.
\begin{itemize}
\item \textbf{Source features.}
We fitted a logistic regression on the development windows.
The eight predictors were statement length, counts of binders and instance binders, name length, module depth, number of theorems in the module, number of modules importing it, and whether the namespace matches a directory in the module path.
\item \textbf{Open-weight judge.}
We used Qwen4-35B-A3B, a mixture-of-experts model with 35 billion parameters and open weights, run locally in 4-bit precision.
For each lemma it receives the module, the statement and the docstring.
We asked, ``Mathlib sometimes moves a single lemma to a more basic file (one that this module imports) when the lemma does not need this file's material and would be useful earlier in the library.
Should this lemma be moved to a more basic file?
Answer yes or no.''
The score is the log-probability of ``yes'' minus that of ``no''.
\item \textbf{Readout.}
We fitted a linear model to the judge's internal activations at the last token of the question (layer~32) using the development windows.
It tests whether the activations predict moves better than the direct answer.
\item \textbf{Weight edit.}
One neuron of layer~32 is overwritten so that it computes the readout and writes it in the direction that raises ``yes'' over ``no''.
Its strength was chosen on the development windows.
\item \textbf{Weight programming with feedback}, over 12 rounds.
In each round, Claude (Opus~5.5) wrote a network of at most 16 units over the eight features, the judge's score and the readout, after reading diagnostics on four development windows.
A new network replaced the current one only if it raised the mean AUC on the three other development windows by at least .01, and Claude received only that rounded result as feedback.
This rule, the ladder of Blum and Hardt~\cite{blum2015ladder}, limits how far repeated selection can fit the selection data.
Its controls are random edits under the same rule and the same network trained by gradient descent.
\item \textbf{Frontier judge.}
We asked Claude Opus~5.5 the open-weight judge's question once per lemma, with the same information.
We also asked for its probability (0 to 100) that the answer is yes.
We used that probability as the score.
Each call ran without tools, files, memory or project instructions, from an empty folder, and nothing was tuned.
\end{itemize}

\paragraph{Training cutoffs.}
Anthropic gives June 2026 as the training-data cutoff for Claude Opus~5.5 (Appendix~\ref{sec:wsp}).
Only the two windows beginning in July and October 2026 fall entirely after that date.
We report the April to July window separately.
For the open-weight model we estimated familiarity with Mathlib by month.
Theorem names created before July 2024 are more familiar to it ($-1.16$ nats per token, against $-1.38$ to $-1.47$ for later months), but the drop is below the threshold our protocol fixed for declaring a cutoff.
Each method was frozen before the test windows were scored.
We added the Claude judge after seeing the results of the other methods, and fixed its prompt before any test lemma was judged.
It was scored once on the full test set, after an interim look at the July to October window that changed neither the prompt nor the scoring rule.

\subsection{Results}

\begin{table}[!htbp]
\centering\footnotesize
\begin{tabular}{@{}L{0.34\textwidth} c c c c c c@{}}
\toprule
 & \multicolumn{3}{c}{AUC per test window} & \multicolumn{2}{c}{mean AUC} & within module\\
\cmidrule(lr){2-4}\cmidrule(lr){5-6}
method & Apr--Jul$^{*}$ & Jul--Oct & Oct--Dec & post & all three & post\\
\midrule
\multicolumn{7}{@{}l}{\emph{no language model}}\\
source features (8) & .710 & .583 & .622 & .602 & .638 & .517\\
\multicolumn{7}{@{}l}{\emph{open-weight model, Qwen4-35B-A3B}}\\
judge, yes minus no & .493 & .562 & .433 & .498 & .496 & .477\\
readout of its activations & .614 & .612 & .538 & .575 & .588 & .531\\
judge after the weight edit & .495 & .566 & .432 & .499 & .498 & .477\\
\multicolumn{7}{@{}l}{\emph{networks over the features, the judge and the readout}}\\
programmed by Claude, 12 rounds & .613 & .625 & .512 & .568 & .583 & .502\\
random edits, same selection rule & .652 & .640 & .541 & .590 & .611 & .534\\
trained by gradient descent & .636 & .628 & .532 & .580 & .599 & .496\\
\multicolumn{7}{@{}l}{\emph{frontier model, Claude Opus~5.5, one call per lemma}}\\
yes/no answer & .553 & .588 & .593 & .591 & .578 & .586\\
stated probability & .653 & .713 & .734 & .724 & .700 & .671\\
\bottomrule
\end{tabular}
\caption{Moves within Mathlib. Of the 2{,}450 sampled lemmas in the 2026 test windows, 455 moved (194 of 1{,}034 in Apr--Jul, 157 of 818 in Jul--Oct and 104 of 598 in Oct--Dec). Entries give AUC, with 0.5 corresponding to chance. The column \emph{post} denotes the two windows after the frontier model's stated training cutoff. The last column compares moved and unmoved lemmas of the same module in those windows. $^{*}$May overlap the frontier model's training data. The networks use a readout fitted on the first four development windows.}
\label{tab:mlmoves}
\end{table}

\paragraph{Direct answers and activations.}
Over all three test windows, the open-weight model scored .496 when asked directly.
A linear readout of its activations reached .588 (interval for the difference $[+.034,+.155]$).
The weight edit shifted nearly all scores by about the same amount, with little change to the ranking (interval $[-.003,+.007]$).
The model solved 39 of the 40 MATH-500 problems before the edit and all 40 afterward.

\paragraph{Programmed weights.}
None of the twelve revisions passed the acceptance threshold.
On the test windows the initial network scored .583, compared with .611 for random edits under the same rule (interval for the difference $[-.048,-.009]$) and .599 for gradient descent ($[-.040,+.009]$).
Random edits increased the weight on module size.
The proposed revisions continued to favor the model's answer and the readout.

\paragraph{Graded and binary predictions.}
In the two windows following its stated training cutoff, the frontier model's probabilities yielded a mean AUC of .724.
Its advantage over the open-weight model (.498) and the readout (.575) had intervals of $[+.152,+.299]$ and $[+.048,+.247]$, respectively.
Against source features (.602), the interval included zero ($[-.005,+.239]$).
Its binary answers gave an AUC of .591.
It answered yes for only 10 to 11\% of lemmas.
The stated probabilities distinguish lemmas to which it gave the same binary answer.

\paragraph{Within modules.}
The strongest single feature on the development windows was the number of theorems in a module (AUC .625, smaller modules first).
It is constant within a module.
Restricting the comparisons to lemmas in the same module gave .517 for the source features and .671 for the frontier model's stated probability on the two post-cutoff windows.
In exploratory work the model also suggested looking for a mismatch between namespace and directory, explicit typeclass binders and large files named \texttt{Basic}.
These observations suggest hypotheses for separate tests.

\paragraph{Limits.}
The earlier April--July window may overlap training data.
The frontier model scored .653 there, compared with .710 for the source features.
This comparison cannot rule out prior exposure to a proposal or discussion.
None of the test docstrings mentioned such a plan.
Both models saw statements without the surrounding section variables.
We used one prompt and one run for each model.
The frontier model cost approximately 1.3 US cents per lemma at the quoted API prices (32 US dollars for the test).
Testing a language model as a second-stage ranker for project transfers would require a separate evaluation with future outcomes and a fixed review budget.

\FloatBarrier
\section{Corpora and audits at scale}\label{sec:audits}

\subsection{Project and library snapshots}\label{sec:corpora}

Table~\ref{tab:corpora} lists the principal snapshots for the audits and case studies.
The three human formalization projects are the Carleson project, the polynomial Freiman--Ruzsa project PFR and \emph{Prime Number Theorem and More} (PNT+)~\cite{pntplus}, of which we built the core library.

\emph{grh-lean}~\cite{grhlean} is a public Lean~4 development.
Its README states that it proves the Riemann Hypothesis and the Generalized Riemann Hypothesis for Dirichlet $L$-functions, that its Lean text was written by Claude following Levent Alpöge's proof, and that the proof has passed machine checks only.
We use it as a corpus.
Its mathematical claims play no role here.
All our grh-lean numbers refer to its readable edition.

\emph{Corpus~B} is the original Lean proof from which grh-lean was rewritten.
It comprises 175{,}187 compiled modules by Levent Alp\"oge with Claude, published as a split archive together with a short note~\cite{alpoge2026}.
The grh-lean README describes the repository as a shorter rewriting of that proof, with parts ported and then rewritten.
The two share few names.
Of the 1{,}151 distinctive names (at least 18 characters) of grh-lean's pure theorems, 63 occur in Corpus~B's source.
Because grh-lean already contains a shorter version of this material, the portability study in Appendix~\ref{sec:corpusb} also excludes statements close to grh-lean.

\begin{table}[!htbp]
\centering\footnotesize
\begin{tabular}{@{}L{0.14\textwidth}L{0.12\textwidth}L{0.27\textwidth}L{0.22\textwidth}L{0.13\textwidth}@{}}
\toprule
corpus & corpus creators & snapshot (Lean, Mathlib) & size & used in\\
\midrule
Carleson project & humans & cutoff \texttt{cf5e278}, 9 Jul 2025 (v4.22.0-rc2, \texttt{fb81db9}); HEAD \texttt{f7487cc} & 2{,}199 eligible theorems at the cutoff; 2{,}613 at HEAD & Sec.~\ref{sec:carleson}, \ref{sec:ablations}, \ref{sec:failures}\\
PFR & humans & \texttt{d22ce56} & 1{,}018 theorems & App.~\ref{sec:impl}, \ref{sec:neighbours}\\
PFR cutoff & humans & \texttt{30d2b36}, 8 Nov 2024 (v4.14.0-rc1, \texttt{88fac4f}); HEAD \texttt{33488bf} & 982 theorems, 680 without \lean{sorry} & Sec.~\ref{sec:pfr}\\
PNT+ (core) & humans & \texttt{471f10c} & 2{,}425 theorems & App.~\ref{sec:impl}, \ref{sec:neighbours}\\
grh-lean & Claude (AI) & v4.35.0, \texttt{56a0058} & 21{,}058 theorems, 1{,}420 pure & App.~\ref{sec:impl}, \ref{app:ablation}, \ref{sec:failures}\\
Corpus~B & L.~Alp\"oge with Claude & v4.33.1, \texttt{0df444a} & 175{,}187 modules, 811{,}813 theorems & App.~\ref{app:ablation}, \ref{sec:corpusb}, \ref{sec:neighbours}\\
MathlibLemma & LLMs, screened & v4.25.0-rc2, \texttt{d0670ee} & 1{,}506 files & App.~\ref{sec:mathliblemma}\\
Mathlib $T_0$, $T_1$ & humans & \texttt{0df444a} (21 Aug 2026), \texttt{56a0058} (13 Oct 2026) & 251{,}993 and 258{,}174 theorems & Sec.~\ref{sec:carleson}, \ref{sec:ablations}\\
\bottomrule
\end{tabular}
\caption{Corpora. Commit hashes are abbreviated to seven characters. Appendix~\ref{sec:repro} gives twelve.}
\label{tab:corpora}
\end{table}

\subsection{A 175{,}187-module corpus}\label{sec:corpusb}

Streaming all \texttt{.olean} files of Corpus~B took 384\,s at about 91\,MiB per worker.
The numbers below have different denominators, which we keep apart.
\begin{itemize}
\item \textbf{Census.} 1{,}945{,}519 compiled declarations, of which 811{,}813 are theorems after filtering and 94{,}194 are pure.
The audit found no custom axiom, no \lean{sorryAx} and no \lean{ofReduceBool}.
\item \textbf{Coverage check.}
The candidates are all pure theorems whose best gated score is at least 0.55, together with random samples of 6{,}000 in $[0.45,0.55)$ and 2{,}000 in $[0.20,0.45)$, 66{,}272 in all, packed into 677 batches by module.
An initial run used Stage~3 under a 70-minute budget and reported the 449 batches that finished, 51{,}771 theorems biased towards high scores.
We have now run all 677 batches under Lean v4.33.1 with four workers, in both directions and with the kernel replay of Appendix~\ref{sec:stage3}.
Every verdict of the initial run was reproduced.
One batch exceeded its time limit.
By repeatedly halving it we isolated one theorem that did not finish within 15 minutes.
This left 66{,}271 checked theorems.
Of the individual one-step checks, one timed out and 100 raised an exception.

  Of the 66{,}271 theorems checked, 1{,}675 (2.5\%) are covered in one step in the project environment.
For another 93 theorems the search found a witness only in the reverse direction, deriving a Mathlib statement from the project theorem.
  Lean's kernel verified a proof using Mathlib alone for 1{,}565 theorems (2.4\% of all 66{,}271 checked), including all 173 cases of mutual coverage.
  For the remaining 110 of the 1{,}675, every proof found uses an instance declared by Corpus~B (65 distinct instances).
  Mathlib may supply another instance, which the check does not try.
  Coverage by Mathlib alone varied with the score.
  It reached 7.1\% in $[0.90,1]$ (841 of 11{,}808), 2.0\% in $[0.75,0.90)$ (321 of 16{,}149) and 1.1\% in $[0.55,0.75)$ (329 of 30{,}314).
  In the random samples it was 1.1\% in $[0.45,0.55)$ (63 of 6{,}000) and 0.6\% in $[0.20,0.45)$ (11 of 2{,}000).
  The selection depends on the score and leaves out theorems below 0.20, so the pooled rate is not a rate for the corpus.
  The initial analysis reported 1{,}511 of its 51{,}771 theorems (2.9\%) as covered. 1{,}445 of them (2.8\%) are covered by Mathlib alone.
\item \textbf{Portability.}
We selected pure theorems with no internal dependencies, at least 1{,}500 proof nodes, not glue, gated cosine below $0.75$ against both grh-lean and Mathlib, and in a module that imports only Mathlib.
We kept the largest such theorem per module, which gives 1{,}727 modules.
Of these, 1{,}505 (87.1\%) compile unchanged under Lean v4.35.0 and Mathlib $T_1$, each within 90 seconds, and each named target theorem depends only on standard axioms.
The check asks the compiled environment for the target by its fully qualified name and collects its axioms structurally.
An earlier implementation parsed the text of \texttt{\#print axioms} and reported 1{,}494.
Most of the 222 failures reflect changes between Mathlib versions.
These involve implicit arguments (70), renamed or removed API elements (57) and tactic behavior (44).
None timed out.
The success rate applies only to this selected pool.
\end{itemize}

\subsection{How similar are Stage-2 neighbors?}\label{sec:neighbours}

Stage~2 measures the share of theorems with a cosine similarity of at least $0.95$ to a theorem in another module.
On compiled files it is 39.5\% for Corpus~B, against 9.6\%, 9.5\% and 10.4\% for the Carleson project, PFR and the core of PNT+. Table~\ref{tab:ablation}(b) gives a different measure for the 94{,}194 pure theorems of Corpus~B. It reports how many review items are saved by treating each group as one item.

These numbers measure how often statements share their constants.
Whether two neighbors say the same thing is a different question.
In a stratified sample of 6{,}757 Corpus~B pairs, 1{,}525 had cosine in $[0.98,1]$. Stage~3 found proofs in both directions for 110 of those pairs (7.2\%) and in just one direction for another 2.3\%.
Statements with identical sets of constants can differ in quantifier order, implication direction or how their parameters are used. Methods that compare statement structure can distinguish cases that these sets alone cannot~\cite{lessmann2026}.
The human sample covers three built repositories, so we draw no conclusion about AI against human authorship from it.

\subsection{An LLM-generated lemma library}\label{sec:mathliblemma}

MathlibLemma~\cite{liu2026mathliblemma} releases 1{,}506 screened proof files.
Under its pinned toolchain (Lean v4.25.0-rc2, Mathlib \texttt{d0670ee8}), 32 of them fail to compile and in three the target declaration is missing.
The remaining 1{,}471 files contain 2{,}007 declarations, of which 513 are compiler-generated (\texttt{\_simp\_} and \texttt{\_proof\_} auxiliaries and equation lemmas).
That leaves 1{,}494 named declarations in 1{,}466 files.
In the other five files every declaration is compiler-generated, because the target is a definition or a structure.
In 1{,}442 files exactly one declaration carries the name of the file's target lemma.
We call it the \emph{screened lemma}.
In 23 of the other 24 files no declaration carries that name, because the prover renamed the lemma, sometimes apparently changing the statement.
In one file two declarations match.
We ran the pure-Lean tool, built under the pinned toolchain, against the same pinned Mathlib.
The Lean tool reads all 1{,}494 named declarations found by the reference pipeline and one additional declaration. It identifies 1{,}443 screened lemmas.
\begin{itemize}
\item \textbf{Coverage.} 326 of the 1{,}443 screened lemmas (22.6\%) are covered by Mathlib in one step.
Of these, 134 admit mutual coverage, for example \lean{taylorWithinEval_eq_f_at_center} against \lean{taylorWithinEval_self}, and 192 one way, for example \lean{HasDerivAt.neg'} by \lean{HasDerivAt.fun_neg}.
Across the full run, all 356 forward witnesses passed the Mathlib-only kernel check. The count of 326 above is restricted to screened lemmas.
The reference pipeline found 248 of 1{,}442 (17.2\%).
The pools differ.
The tool adds every Mathlib theorem that the proof term cites, as Stage~3 prescribes, and the reference added fewer.
On the 1{,}494 declarations of both runs the verdicts agree for 1{,}383.
The tool covers 95 more, 70 of them with a larger pool, and misses 16 covered by the reference.
The reference certified 11 of these through core lemmas such as \lean{congrArg} and \lean{Fin.ext} and two through compiler-generated \texttt{simp} lemmas, none of which are in the tool's Mathlib pool, and three through Mathlib lemmas that the tool's pool missed.
These figures estimate how much of the library Mathlib already covers.
They are not defect rates, since a specialization can still be a useful corollary.
\item \textbf{Placeholders and axioms.}
Four definitions are vacuous placeholders of the form \texttt{def IsLowerSemicontinuousAt \dots := True}, and theorems about them are proved by \texttt{simp}.
One file declares a custom \texttt{axiom}.
We confirmed both findings by hand in the public files.
\item \textbf{Unused hypotheses.}
The corrected detector (Appendix~\ref{sec:stage3}) flags 189 of the 685 named declarations with a \texttt{Prop} hypothesis (27.6\%), and 183 of 657 screened lemmas, against 17 of 1{,}390 theorems in the Carleson project at the cutoff and 5 of 971 pure theorems in grh-lean (rerun on a later build, with 1{,}369 pure theorems).
The first version flagged 187 of 679 named declarations, 17 of 1{,}389 and 5 of 969.
Opening the binders adds six declarations with a \texttt{Prop} hypothesis and two unused ones.
\end{itemize}
An earlier summary of this audit reported 253 covered among 1{,}528 theorems.
It could not be reproduced from the per-declaration records.

\FloatBarrier
\section{Failure cases and diagnostic checks}\label{sec:failures}

\subsection{Failure 1: theorems stated with the project's own definitions}

A result can be general in substance but stated through the project's own definitions.
A specialist may recognize a general statement behind those definitions.
In v1, within each tier of equal coverage and glue status, its key puts every statement that mentions a project constant below every statement that does not.
The effect is large.
\begin{itemize}
\item \textbf{At the cutoff for the Carleson project.}
The first tier, pure theorems that are neither covered nor glue, holds 440 theorems, so the first impure theorem appears at rank 441.
Of the 906 theorems in \texttt{ToMathlib/}, 543 (59.9\%) are impure.
The best of them ranks 444 and their median rank is 836.
Of the 52 documented transfers only 2 are impure, at ranks 929 and 1{,}203.
In the Carleson project, what moved to Mathlib was mostly stated in Mathlib's vocabulary already.
(Of GT1's 76 positives, 25 were impure. 24 of these are not transfers under the documentary labels.)
\item \textbf{At the PFR cutoff.}
In PFR, 67 of the 94 transferred theorems mention a project declaration in their statements. One pull request transferred 64 theorems together with a definition from PFR's \texttt{ForMathlib/} folder, and 59 of those statements mention that definition (Section~\ref{sec:pfr}).
\item \textbf{At the HEAD revision of the Carleson project.} 791 of the 1{,}206 theorems in \texttt{ToMathlib/} (65.6\%) mention a project constant.
Often that constant is a definition that is itself meant for Mathlib.
\item \textbf{In AI-assisted corpora.}
In the two corpora examined, 6.7\% of grh-lean's theorems (1{,}420 of 21{,}058) and 11.6\% of Corpus~B's (94{,}194 of 811{,}813) are pure, against 18.8\% for the Carleson project at HEAD (490 of 2{,}613).
\end{itemize}

To move a lemma that mentions a project definition, a maintainer must either move the definition, find an equivalent in Mathlib or restate the result.
Unfolding the definition may give an unwieldy statement.
The revised ranking treats a definition from a standalone module as portable, which addresses the PFR case.
In Matroid the definitions themselves depended on other project modules (Section~\ref{sec:rounds}).

\subsection{Failure 2: statements weaker than their proofs}

LeanMine ranks each named theorem as a unit, using features of both its statement and its proof.
An intermediate step of a machine-written proof can establish a stronger result.
Among the grh-lean candidates we ported to standalone files is a bound on singular minors of matrices along a group orbit, weighted by a function of positive type.
As stated, the bound is vacuous on $\mathrm{GL}_4(\mathbb F_3)$.
It gives $241/240$ for a fraction whose true value is $49/130$.
Its proof, however, controls the full kernel-size moment.
Extracting this stronger result required examining an intermediate step that LeanMine does not analyze.

\subsection{Failure 3: one-step coverage misses easy derivations}

The false positive at rank 57 (Table~\ref{tab:case}) shows a typical miss.
The cutoff Mathlib already contained \lean{ENNReal.mul_div_mul_comm} in a stronger form, with hypotheses of the form $c\neq0\lor d\neq\infty$.
Instantiating it requires building the disjunctions \texttt{Or.inr hd} and \texttt{Or.inl hc} from the project theorem's hypotheses.
The v1 search assigns only existing hypotheses, so it left this statement uncovered.
Corollaries provable by short tactic chains can escape detection.
We do not know how far a bounded tactic search would raise the 2.4\% coverage rate in the selected Corpus~B sample.

\subsection{Failure 4: the verifier's verdicts are directional search results}

A failed search in one direction is not a proof of non-implication.
Take \texttt{primary (n : Nat) : n + 0 = n} and \texttt{withTrivial (n : Nat) (\_h : True) : n + 0 = n}.
Stage~3 finds a witness from the first to the second but not back, because it cannot supply \lean{True.intro}.
Yet the reverse adapter \texttt{fun n => withTrivial n True.intro} type-checks.
This is why the verdict is called ``one-direction witness found''.

\subsection{Failure 5: diagnostics with blind spots}

Executable controls revealed three problems in earlier diagnostics.
The following comparisons document how the corrections affected the reported counts.
\begin{itemize}
\item \textbf{The unused-hypothesis detector.}
In the example \texttt{(P : Prop) -> P -> True}, the proof ignores both the proposition parameter and the proof supplied for it. The original detector reported zero unused proof hypotheses. After opening the binders in context, the corrected detector reports one, the proof of \texttt{P}.
On the corpora of Appendix~\ref{sec:audits} the counts change by at most two.
\item \textbf{The portability axiom check.}
The original parser accepted a compiler output in which an unrelated theorem had no axioms, even though the target theorem depended on a custom axiom.
The check now asks the environment for the named target and collects its axioms structurally.
It passes 1{,}505 ports instead of 1{,}494.
The text parser had rejected eleven targets that the structural check accepted. Their proofs depend only on \lean{propext} and \lean{Quot.sound}.
The other failure categories have the same counts as before.
\item \textbf{The coverage check.}
It ran in the project environment, where an instance that the project declares can complete a witness, and it did not separate timeouts from completed searches.
LeanMine now records timeouts and checks whether each forward witness uses only Mathlib and its dependencies before submitting it to the kernel (Appendix~\ref{sec:stage3}).
The kernel accepted every witness submitted. For 66 of the 1{,}511 Corpus~B theorems flagged in the initial analysis, all witnesses found relied on a project instance and failed the Mathlib-only check. The same happened for 12 grh-lean theorems.
\end{itemize}

\subsection{Failure 6: the ranking can be steered}

The key is transparent, so a project, or a model that writes one, could move its theorems up without making them more useful.
Unfolding a project definition can remove a reference from a statement. If no project references remain and all other declarations belong to Mathlib or its dependencies, the statement is pure.
Introducing additional distinct subterms into a proof can raise \texttt{ProofNodes} up to its cap. Either change can improve the v1 rank even if the theorem is no easier to reuse.
The checks that read terms are harder to steer.
The axiom audit follows every dependency, so a proof cannot hide a \lean{sorry}, and every coverage witness is checked by the kernel.
A coverage verdict can still be avoided.
The candidate pool contains the Mathlib theorems that the proof cites, so a proof that does not cite a covering theorem leaves its retrieval to Stage~1 alone.
We have not tested how easily the ranking can be steered in practice.

\subsection{Additional limits on measurement}\label{app:measurement}

The \texttt{ProofNodes} cap of 20{,}000 affects two of 2{,}199 theorems in the Carleson project, at ranks 951 and 2{,}158.
All 50 top candidates in the Corpus~B portability pool reach it, so proof size cannot break ties among them. For theorems tied on the earlier criteria, v1 orders them by name.
The effect of a cap can therefore change with the population.
The v1 constants were chosen during development on grh-lean and Corpus~B, before observing the transfer labels.

The retrospective comparisons do not measure reviewer time, nor have we compared LeanMine with Loogle, LeanSearch or \texttt{exact?} at a fixed budget.
A stronger coverage search could use bounded tactic sequences or equivalence hashing.
The engineering question is how much additional coverage a given time budget buys.

\FloatBarrier
\section{Reproducibility}\label{sec:repro}

\begingroup\small
The tool and its pipeline are available at \url{https://github.com/leanmine-project/leanmine}.
The following snapshots use 12-character commit hashes.
\begin{itemize}[nosep,before=\raggedright]
\item \textbf{Carleson project} at cutoff \texttt{cf5e2782868a} (Lean v4.22.0-rc2, Mathlib \texttt{fb81db9b3272}), endpoint \texttt{67e67bf1f7b5}, HEAD snapshot \texttt{f7487cc9da4d}.
\item \textbf{Mathlib} $T_0$ \texttt{0df444a360ea}, $T_1$ \texttt{56a005855ea1}.
\item \textbf{grh-lean and the ports} use Lean v4.35.0, Mathlib $T_1$.
\item \textbf{MathlibLemma} uses Mathlib \texttt{d0670ee88d41} (Lean v4.25.0-rc2).
\item \textbf{PFR benchmark} at cutoff \texttt{30d2b368c0e3} (Lean v4.14.0-rc1, Mathlib \texttt{88fac4fdcd3f}), endpoint \texttt{33488bffbe72}.
\item \textbf{Corpus~B} archive parts 01--14 at \url{https://alpo.ge}~\cite{alpoge2026}, Lean v4.33.1, Mathlib $T_0$.
\end{itemize}
The pipeline builds the tool with a project's Lean toolchain and ranks the theorems of the built project.
\begin{verbatim}
python3 pipeline/leanmine.py run --project-dir <project>
\end{verbatim}

Each round of Section~\ref{sec:rounds} had a protocol with Part~A, committed before any held-out data, Part~B, committed when the ranking was fixed, and a dated log of the rules applied.
The frozen commits for v3 and v4 are \texttt{9721366} and \texttt{86ac388}, respectively.
Both use v3's ranking.
These hashes refer to our working repository.
The open-weight model of Appendix~\ref{sec:mlmoves} is \texttt{mlx-community/Qwen4-35B-A3B-4bit-text} at revision \texttt{a273992c21ff}, run with MLX at batch size~1, because batched passes change its expert routing and hence its scores.

\par\endgroup
\clearpage

\begingroup\small\raggedright
\nocite{*}
\bibliographystyle{plain}
\bibliography{refs}
\endgroup

\end{document}